\documentclass[10pt,twocolumn,letterpaper]{article}
\usepackage[pagenumbers]{cvpr}
\usepackage{subcaption}
\usepackage{graphicx}
\usepackage{amsmath}
\usepackage{amssymb}
\usepackage{booktabs}
\usepackage{multirow}
\usepackage{makecell}
\usepackage{array}
\usepackage{xcolor}
\usepackage{colortbl}
\usepackage{pifont}

\makeatletter
\renewcommand{\paragraph}{\@startsection{paragraph}{4}{\z@}{0.5ex \@plus 0.3ex \@minus 0.1ex}{-1em}{\normalfont\normalsize\bfseries}}
\makeatother

\usepackage{bm}            %
\usepackage{wrapfig}       %
\usepackage{algorithm}     %
\usepackage{algpseudocode} %
\usepackage{tabularx}

\newcommand{\method}{\textsc{DipMem}\xspace}

\newcommand{\llm}{\mathrm{LLM}}

\definecolor{groupbg}{HTML}{F1F3F5}  %
\definecolor{refgroupbg}{HTML}{FAFBFC} %
\definecolor{refrowtext}{HTML}{747E88} %
\definecolor{tablemuted}{HTML}{89929B}
\definecolor{bestbg}{HTML}{A5D6A7}   %
\definecolor{secondbg}{HTML}{D8EDD9} %
\definecolor{oursbg}{HTML}{D6E6F7}   %
\providecommand{\first}[1]{\cellcolor{bestbg}\textbf{#1}}
\providecommand{\second}[1]{\cellcolor{secondbg}#1}
\newcommand{\ourskey}{{\setlength{\fboxsep}{1pt}\colorbox{oursbg}{Blue}}}
\newcommand{\markkey}{{\setlength{\fboxsep}{1pt}\colorbox{bestbg}{\textbf{Best}}/\colorbox{secondbg}{second best}}}

\newcommand{\papertablestyle}{%
  \normalsize
  \setlength{\tabcolsep}{3.5pt}%
  \setlength{\aboverulesep}{1.5pt}%
  \setlength{\belowrulesep}{1.5pt}%
  \renewcommand{\arraystretch}{1.0}%
}
\newcommand{\tablegroup}[2]{%
  \addlinespace[3pt]
  \rowcolor{groupbg}[0pt][0pt]\multicolumn{#1}{@{}l@{}}{%
    \hspace{4pt}\rule{0pt}{2.1ex}\textbf{#2}}\\[1.5pt]
}

\definecolor{cvprblue}{rgb}{0.21,0.49,0.74}
\usepackage[breaklinks,colorlinks,allcolors=cvprblue,hypertexnames=false]{hyperref}
\hypersetup{
  pdftitle={DipMem: Hour-Scale Narrative Video Generation via Text-Guided Retrieval of Diversity-Preserving Memory},
  pdfauthor={Qixin Hu, Youngrae Kim, Hong-En Chen, C.-C. Jay Kuo}
}

\title{DipMem: Hour-Scale Narrative Video Generation \\ via Text-Guided Retrieval of Diversity-Preserving Memory}
\author{%
Qixin Hu\textsuperscript{*}\quad
Youngrae Kim\textsuperscript{*}\quad
Hong-En Chen\quad
C.-C. Jay Kuo\\
University of Southern California\\[0.8em]
\normalsize Project Page: \url{https://dipmem.github.io}
}
\date{}

\newcommand{\teaserwidth}{0.92\textwidth}
\newcommand{\qualitativewidth}{0.94\textwidth}

\begin{document}
\twocolumn[{%
\renewcommand\twocolumn[1][]{#1}%
\maketitle
\providecommand{\teaserwidth}{\textwidth}
\begin{center}
  \centering
  \captionsetup{type=figure}
  \includegraphics[width=\teaserwidth]{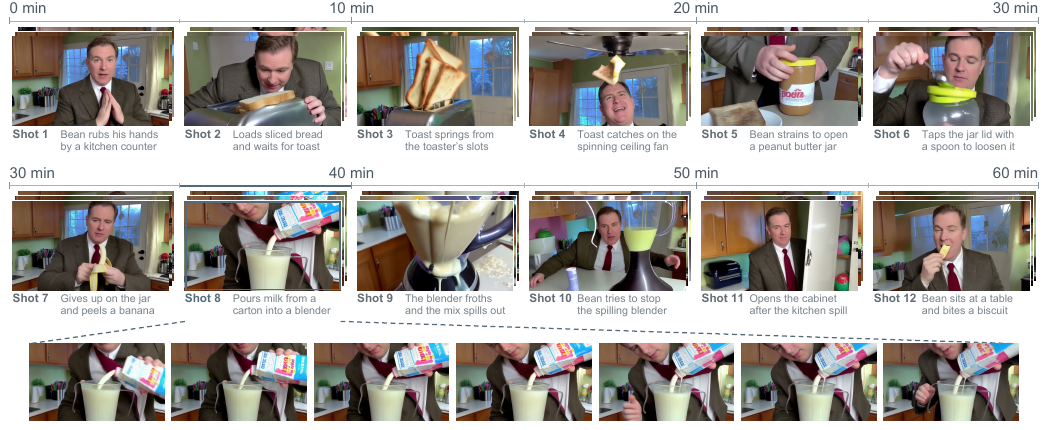}
\captionof{figure}{\textbf{Training-free hour-scale narrative video generation.}
  \method uses diverse shot memories and text-guided retrieval to follow changing prompts.
  In this one-hour, 12-shot example, the protagonist and kitchen stay consistent; the bottom row expands Shot~8.}
  \label{fig:teaser}
\end{center}%

}]
\begingroup
\renewcommand{\thefootnote}{*}
\footnotetext{Equal contribution.}
\endgroup

\begin{abstract}
Autoregressive (AR) video diffusion can generate videos of arbitrary length, but existing training-free methods focus on a single prompt.
Multi-shot narratives change prompts and often return to earlier characters and places long after they have left the attention window.
The generator therefore needs a memory of earlier shots, yet keeping the full key-value (KV) history is redundant and grows with video length.
We propose \textup{\method}, a training-free method that adds such a memory to existing AR video models.
\textup{\method} stores each shot as a compact shot memory: a shot sink, which keeps one complete frame as a spatial reference, and a few diverse tokens, which cover how the shot changes.
For each new prompt, text-guided retrieval asks a large language model (LLM) which earlier shots are relevant and reads only their shot memories.
Because each shot memory has a fixed size, the memory grows only with the number of shots, which supports hour-scale narratives.
On ST-Bench, \textup{\method} improves aesthetic quality, prompt adherence, and shot cut accuracy over the native Self Forcing and LongLive 2.0 backbones, and reproduces earlier subjects more consistently when the story returns to them.
\end{abstract}

\section{Introduction}
\label{sec:intro}

\begin{figure*}[t]
  \centering
  \includegraphics[width=0.95\textwidth]{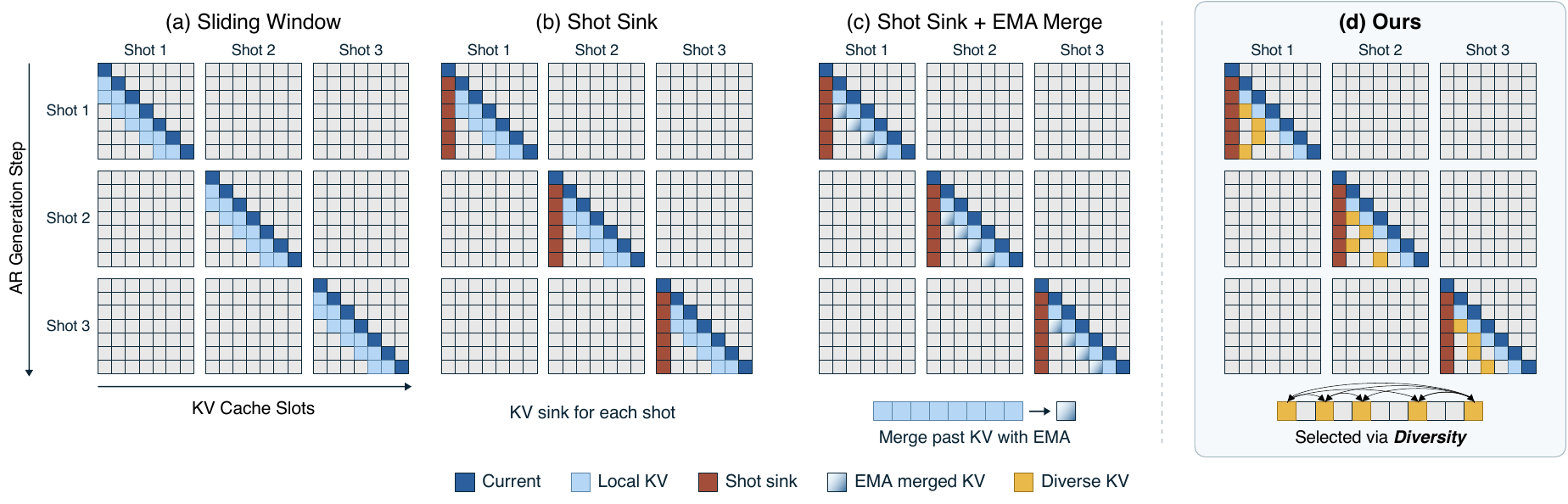}
  \caption{\textbf{Within-shot memory strategies.}
  \textbf{(a)} A sliding window keeps only recent KV.
  \textbf{(b)} A shot sink also keeps the first frame of each shot as a complete spatial reference, but misses later changes.
  \textbf{(c)} Exponential moving average (EMA) merging blends past KV states.
  \textbf{(d)} \method keeps a shot sink and diverse tokens, which cover the different states of the shot.}
  \label{fig:memory_patterns}
\end{figure*}

Most video content is made of shots joined by cuts, and a story moves
forward by switching between characters and places, often returning to ones
shown before~\cite{guo2025lct,meng2026holocine,zhang2025storymem}.
The length of each shot varies widely and is often decided only after the
previous shot has been seen.
Most multi-shot generators, however, rely on bidirectional attention, in which
every frame attends to every other frame, so all frames are denoised together
and their number is fixed before sampling.
Joint models generate all shots in one
sequence~\cite{guo2025lct,cai2025moc,meng2026holocine,wang2026multishotmaster,qi2025mask2dit,kara2025shotadapter,wu2025cinetrans,jia2025moga}:
the number and duration of shots are set in advance, and the total length is
bounded by the context seen in training, about a minute in recent
models~\cite{meng2026holocine,jia2025moga}.
Shot-by-shot models generate each shot as a separate clip conditioned on frames
of earlier
shots~\cite{zhang2025storymem,an2026onestory,vandersanden2026emvid,wang2026subjectanchor},
which removes the limit on the number of shots but fixes the length of each shot
to the clip length of the base model.
In both cases, the length of a shot is decided before it is generated, and none
of its frames can be shown until it is fully denoised.

Autoregressive (AR) video diffusion removes this constraint.
It generates a video chunk by chunk, each conditioned only on the frames before
it, so generation can stop at any point and a video can have arbitrary
length~\cite{yin2025causvid,huang2025selfforcing,zhu2026causalforcing,yang2026longlive,yuan2026helios}.
A shot can thus continue until the next prompt arrives, and its frames are
streamed as they are generated.
However, AR video generation has been developed mostly for single-shot videos:
long-video methods extend one continuous take without
drift~\cite{cui2025selfforcingpp,liu2025rollingforcing,yi2026deepforcing,kim2026memrope,lu2026rewardforcing,li2025stablevideoinfinity},
and interactive methods switch prompts
smoothly~\cite{yang2026longlive,yuan2026helios} or with a
cut~\cite{yesiltepe2026infinityrope}, while treating all past frames as one
sequence with no notion of which shot each frame came from.
Causal multi-shot models~\cite{luo2026shotstream,meng2026causalcine,wu2026cinemem}
address this by training a dedicated generator on 45K to 320K curated
multi-shot videos.
We instead start from an off-the-shelf AR model without such
training, which moves the difficulty to its key-value (KV) cache, the memory of
past frames that each new chunk attends to: \emph{when a new shot begins, what
should the cache hold?}

\begin{figure*}[t]
  \centering
  \includegraphics[width=\textwidth]{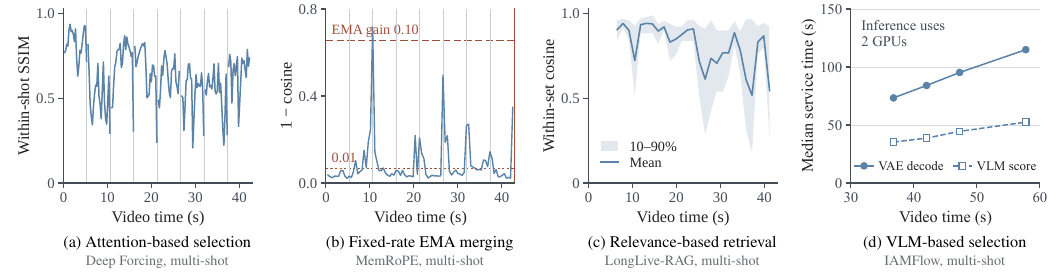}
  \caption{\textbf{Limitations of existing memory strategies in multi-shot generation.} Vertical lines in (a)--(c) mark cuts of one eight-shot story.
  \textbf{(a)} Videos generated with attention-based selection show sharp drops in within-shot structural similarity index measure (SSIM), indicating abrupt frame-to-frame changes.
  \textbf{(b)} DINOv2 feature changes peak at cuts, while each EMA stream uses a fixed update rate regardless of visual change.
  \textbf{(c)} References retrieved by relevance are near-duplicates that add few new views or states.
  \textbf{(d)} VLM-based selection decodes and scores historical frames, requiring an additional GPU and incurring substantial service time.}
  \label{fig:analysis}
\end{figure*}

Answering this question involves two decisions (\cref{fig:memory_patterns,fig:analysis}).
The first is made within a shot: once its frames leave the local window, which of their KV should be kept?
Single-shot policies keep the first frames as an attention sink~\cite{xiao2024streamingllm,yang2026longlive,yi2026deepforcing}, which misses later changes in the shot; keep the most attended tokens~\cite{zhang2023h2o,li2024snapkv,yi2026deepforcing}, with abrupt frame changes observed in our multi-shot example (\cref{fig:analysis}(a)); or average past tokens~\cite{kim2026memrope,lu2026rewardforcing} using fixed update rates that do not adapt to visual changes at cuts (\cref{fig:analysis}(b)).
The second is made across shots: which earlier shots should the new prompt read?
In a long narrative, the relevant shot may lie many shots back.
Retrieving frames by relevance~\cite{hu2026longliverag,ji2025memflow} returns near-duplicates of one moment (\cref{fig:analysis}(c)), and checking candidates visually with a vision-language model (VLM)~\cite{liu2026iamflow} adds substantial service time and requires an extra GPU (\cref{fig:analysis}(d)).
A multi-shot memory should therefore keep a few complementary features of each shot and choose relevant historical shots directly from the prompt text.

\begin{figure*}[t]
  \centering
  \includegraphics[width=\textwidth]{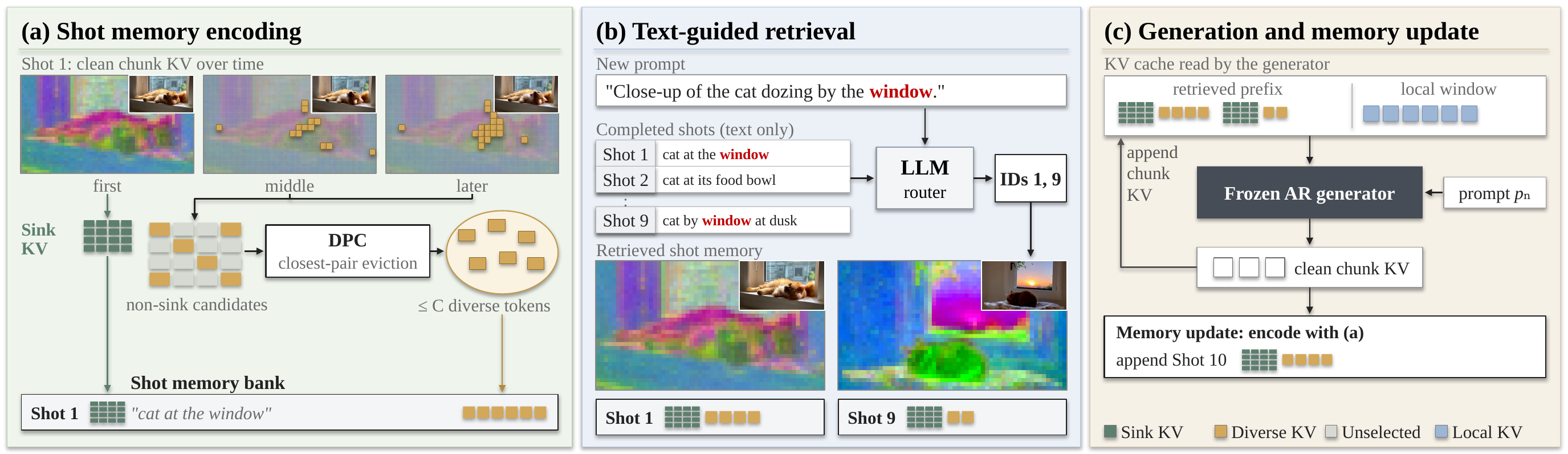}
  \caption{\textbf{Overview of \method.}
  \textbf{(a)} Shot memory encoding stores each shot as a shot sink and at most $C$ diverse tokens selected by DPC, together with its ID and prompt.
  \textbf{(b)} Text-guided retrieval: a text-only LLM router compares the new prompt with the prompts of completed shots and returns the IDs of relevant shots, whose shot memories are read.
  \textbf{(c)} The frozen AR generator attends to the retrieved shot memories alongside its local window. Frames leaving the window are encoded by (a) into the shot memory of their shot.
  Colored maps visualize latent features with the decoded frame inset; squares denote KV tokens.}
  \label{fig:method}
\end{figure*}

We present \method, a training-free method that adds such a memory to existing AR video models (\cref{fig:method}).
\method stores each shot as a \emph{shot memory} with two parts: a \emph{shot sink}, the KV of the first complete frame of the shot, and at most $C$ \emph{diverse tokens} from its remaining frames.
The shot sink gives a complete spatial reference, and the diverse tokens cover how the shot changes afterwards.
The diverse tokens are chosen by Diversity-Preserving Compression (DPC): whenever the budget is exceeded, DPC finds the two most similar Keys and drops the newer one, so repeated content takes one slot and different views remain.
For a new prompt, \emph{text-guided retrieval} asks a text-only LLM, the router, which earlier shots show the same subjects or places, and the generator reads their shot memories alongside its local window.
Each shot memory has a fixed size, so the memory grows only with the number of shots.

Our contributions are summarized as follows:
\begin{itemize}
\item We identify two decisions that multi-shot AR generation adds to the KV cache, what to keep within a shot and which shots to read for a new prompt, and show how existing memory strategies fail at each (\cref{fig:analysis}).
\item We propose \method, a training-free memory that stores each shot as a shot sink and diverse tokens selected by DPC, and reads relevant shots through text-guided retrieval for each new prompt (\cref{sec:method}).
\item On ST-Bench with Self Forcing and LongLive 2.0~\cite{chen2026longlive2}, \method achieves the highest quality, prompt-following, and inter-shot similarity scores among the evaluated training-free methods and leads all three returning-shot metrics; ablations confirm the roles of DPC, the shot sink, and text-guided retrieval (\cref{sec:experiments}).
\end{itemize}

\section{Related Work}
\label{sec:related}

\paragraph{Autoregressive video generation.}
Unlike bidirectional text-to-video models, which generate a fixed-length clip~\cite{wan2025wan,kong2024hunyuanvideo,yang2025cogvideox}, AR video models generate frames causally and reuse a KV cache.
They are trained with per-frame noise levels~\cite{chen2024diffusionforcing}, distilled from a bidirectional teacher~\cite{yin2025causvid,yin2024dmd,yin2024dmd2,zhu2026causalforcing}, or trained on their own rollouts~\cite{huang2025selfforcing}; other AR and streaming designs include~\cite{villegas2023phenaki,henschel2024streamingt2v,kim2024fifo,deng2025nova,jin2025pyramidal,gu2025far,sandai2025magi1,chen2025skyreelsv2,zhang2025framepack,yuan2026helios}.
Longer videos come from training on longer rollouts or on the model's own errors~\cite{cui2025selfforcingpp,liu2025rollingforcing,li2025stablevideoinfinity}, from a frame sink with short-window attention~\cite{yang2026longlive}, or from training-free changes to the cache and positional encoding~\cite{yi2026deepforcing,yesiltepe2026infinityrope,kim2026memrope,shin2026idforcing}.
At a prompt switch, LongLive~\cite{yang2026longlive} recomputes the cache, Helios~\cite{yuan2026helios} interpolates prompt embeddings, and $\infty$-RoPE~\cite{yesiltepe2026infinityrope} keeps only the sink and the last frame to cut to a new scene.
These methods target one continuous take, and we build on them for multi-shot narrative video generation.

\paragraph{KV-cache compression and memory.}
Language models keep initial tokens as attention sinks next to a recent window~\cite{xiao2024streamingllm}, evict tokens by attention~\cite{zhang2023h2o,liu2023scissorhands,li2024snapkv,oren2024tova,cai2024pyramidkv}, merge evicted tokens back~\cite{wan2024d2o}, or retrieve parts of the cache for each query~\cite{tang2024quest,xiao2024infllm,di2025rekv}.
AR video models adopt the same ideas: Deep Forcing~\cite{yi2026deepforcing} enlarges the sink and keeps the tokens that recent frames attend to, MemRoPE~\cite{kim2026memrope} and Reward Forcing~\cite{lu2026rewardforcing} merge past tokens with exponential moving averages, and other policies allocate the budget per head, by predicted future attention, or through quantization~\cite{chen2026pyramidforcing,luo2026futureforcing,ji2026forcingkv,guo2026dummyforcing,xi2026quantvideogen}.
Explicit memories retrieve past frames by text-to-frame attention~\cite{ji2025memflow}, a learned visual embedding~\cite{hu2026longliverag}, or sparse block attention~\cite{zhao2026omnimem}, route attention through object or character slots~\cite{dou2026slotmemory,liu2026slotmem} or between subject and scene memories~\cite{li2026tethermem}, or learn to compress the history~\cite{zhu2025memorizegenerate,wu2025memorypack}; world models retrieve frames by camera overlap~\cite{yu2025contextasmemory,xiao2025worldmem,li2025vmem,joo2026covrag} (see~\cite{chen2026pastframes} for a survey).
Closest to our selection rule, DensityKV~\cite{zhao2026densitykv} limits local density growth in Key space, Surprise Forcing~\cite{shi2026surpriseforcing} keeps frames that are novel with respect to the history, and Focused Forcing~\cite{cai2026focusedforcing} scores frames by attention and distinctiveness, but none of them organizes the memory by shot.
Choosing a diverse subset is a classic problem~\cite{carbonell1998mmr,kulesza2012dpp,gonzalez1985clustering,sener2018coreset}, applied to video summarization~\cite{gong2014diverse}, visual token pruning~\cite{alvar2025divprune}, and frame selection for video understanding~\cite{sun2025mdp3,he2024malmm,shen2024longvu}; \method applies it within each shot through closest-pair eviction.

\paragraph{Multi-prompt and multi-shot video generation.}
Multi-prompt methods turn a prompt sequence into one video, mostly without training, by fusing or rescheduling noise across segments~\cite{wang2023genlvideo,qiu2024freenoise,kim2025syncos}, controlling attention at transitions~\cite{cai2025ditctrl}, chaining clips~\cite{oh2024mevg}, or binding captions to time segments~\cite{yan2025presto,wu2025mint,bansal2024talc}.
LLM planners write scripts or shot lists before generation~\cite{lin2024videodirectorgpt,lian2024lvd,long2024videostudio,wang2024dreamrunner,wu2025movieagent,zheng2024vgot}, and story pipelines first generate consistent keyframes~\cite{zhou2024storydiffusion,zhao2024moviedreamer,xiao2025captaincinema}.
Multi-shot models, evaluated by dedicated benchmarks~\cite{li2026msvbench,he2026entitybench,zhang2025storymem}, add cuts and keep characters and places consistent across them.
Joint models denoise all shots together with full or sparse attention~\cite{guo2025lct,cai2025moc,meng2026holocine,wang2026multishotmaster,qi2025mask2dit,kara2025shotadapter,wu2025cinetrans,wang2025echoshot,jia2025moga,dalal2025tttvideo}, while shot-by-shot and agentic pipelines condition each new shot on earlier keyframes, entity references, or story states~\cite{zhang2025storymem,an2026onestory,he2025cut2next,zhou2026videomemory,vandersanden2026emvid,wei2026memento,wang2026subjectanchor,lai2026groundshot,liu2026reca,huang2026cineweaver,elmoghany2026infinitystory}, some keeping a reference only if it adds new appearance information~\cite{vandersanden2026emvid,lai2026groundshot}.
Causal models trained on multi-shot data stream such videos~\cite{luo2026shotstream,meng2026causalcine,wu2026cinemem,guo2026contextmaster} and select history by uniform sampling per shot~\cite{luo2026shotstream}, visual relevance to the current chunk~\cite{meng2026causalcine,guo2026contextmaster}, or query-wise retrieval of token clusters~\cite{wu2026cinemem}; other AR methods adapt the cache at prompt switches~\cite{tan2026swift,yang2026anchorforcing,chen2026groundedforcing}.
Closest to ours are training-free memories that recall earlier scenes or characters.
Echo-Forcing~\cite{wu2026echoforcing} routes prompts by text-embedding similarity and fuses the KV states of each past scene into one set, IAMFlow~\cite{liu2026iamflow} links characters across prompts with an LLM and retrieves archived frames that cover them, and Weave Forcing~\cite{wang2026weaveforcing} uses an LLM to route character and background slots and masks tokens of compressed memories.
Unlike these memories, \method keeps the original KV of each shot instead of fusing or masking it, and selects shots from prompt text alone, without visual verification.

\raggedbottom
\widowpenalty=10000
\setlength{\textfloatsep}{10pt plus 2pt minus 2pt}
\setlength{\dbltextfloatsep}{10pt plus 2pt minus 2pt}
\section{Method}
\label{sec:method}
\begin{algorithm}[t]
\caption{\method inference with online DPC}
\label{alg:method}
\label{alg:dpc}
\label{alg:dpc_indexed}
\small
\algrenewcommand{\algorithmiccomment}[1]{\hfill\textcolor{black!55}{$\triangleright$~#1}}
\algrenewcommand{\alglinenumber}[1]{\textcolor{black!45}{\scriptsize #1:}}
\algtext*{EndFor}
\algtext*{EndWhile}
\algtext*{EndIf}
\algtext*{EndProcedure}
\begin{algorithmic}[1]
\Require Frozen $G_\theta$; per-shot capacity $C\geq1$
\Statex $\mathcal A$: shot memory bank; $\mathcal H$: completed-shot prompts
\State $\mathcal A,\mathcal H,\mathbf K_1^{\mathrm{loc}},\mathbf V_1^{\mathrm{loc}}\gets\varnothing$
\For{each shot prompt $p_n$}
  \State $J_n\gets\llm(p_n,\mathcal H)$ \Comment{completed shots only}
  \For{each chunk $t$ in shot $n$}
    \For{each KV pair $i$ of shot $j$ leaving the window}
      \State Add to $S_j$ if in the first frame of $j$, else $\Call{DPC}{D_j,i}$
    \EndFor
    \State $(\mathbf K_t^{\mathrm{mem}},\mathbf V_t^{\mathrm{mem}})\gets\operatorname{Read}(\mathcal A,J_n)$
    \State Assemble $(\mathbf K_t^{\mathrm{attn}},\mathbf V_t^{\mathrm{attn}})$ by \cref{eq:context}
    \State $\hat{\mathbf z}_t\gets\operatorname{Sample}_{G_\theta}(p_n,\mathbf K_t^{\mathrm{attn}},\mathbf V_t^{\mathrm{attn}})$; \textbf{emit} $\hat{\mathbf z}_t$
    \State Refresh $(\mathbf K_{t+1}^{\mathrm{loc}},\mathbf V_{t+1}^{\mathrm{loc}})$ with KV of $\hat{\mathbf z}_t$
  \EndFor
  \State $\mathcal H\gets\mathcal H\cup\{(n,p_n)\}$
\EndFor
\Statex
\Procedure{DPC}{$\mathcal D,i$} \Comment{per shot and layer; heap $\mathcal Q$}
  \State Store $(\mathbf k_i,\mathbf v_i)$; $\mathcal D\gets\mathcal D\cup\{i\}$
  \State $\mathcal Q[i]\gets\min_{m\in\mathcal D,\,m<i}d_{mi}$ \Comment{nearest older Key}
  \If{$|\mathcal D|>C$}
    \State $b\gets\operatorname{PopMin}(\mathcal Q)$; $\mathcal D\gets\mathcal D\setminus\{b\}$ \Comment{newer endpoint}
    \State Discard $(\mathbf k_b,\mathbf v_b)$; maintain $\mathcal Q$ over $\mathcal D$
  \EndIf
\EndProcedure
\end{algorithmic}
\end{algorithm}

\begin{table*}[t]
\centering
\caption{\textbf{Multi-shot generation on ST-Bench.} Metrics are defined in \cref{sec:exp_setup}; higher is better.
\markkey{} within each training-free backbone. Gray rows are bidirectional references. \method ranks first or second on every metric among training-free methods.}
\label{tab:main}
\papertablestyle\footnotesize\setlength{\tabcolsep}{3pt}
\begin{tabularx}{\linewidth}{@{}l*{8}{>{\centering\arraybackslash}X}@{}}
\toprule[0.8pt]
\multirow{2}{*}{Method} & \multicolumn{2}{c}{Quality} & \multicolumn{2}{c}{Prompt following} & \multicolumn{2}{c}{Consistency} & \multicolumn{2}{c}{Shot transition} \\
\cmidrule(lr){2-3}\cmidrule(lr){4-5}\cmidrule(lr){6-7}\cmidrule(lr){8-9}
& Aes. & MUSIQ & Global & Shot & Intra & IVS & STA & SCA \\
\midrule
\addlinespace[3pt]
\rowcolor{refgroupbg}[0pt][0pt]\multicolumn{9}{@{}l@{}}{%
  \hspace{4pt}\rule{0pt}{2.1ex}\textcolor{refrowtext}{\textbf{Bidirectional (reference)}}}\\[1.5pt]
\textcolor{refrowtext}{CineTrans} & \textcolor{refrowtext}{61.95} & \textcolor{refrowtext}{72.28} & \textcolor{refrowtext}{22.90} & \textcolor{refrowtext}{21.09} & \textcolor{refrowtext}{83.02} & \textcolor{refrowtext}{92.84} & \textcolor{refrowtext}{31.93} & \textcolor{refrowtext}{81.25} \\
\textcolor{refrowtext}{MultiShotMaster} & \textcolor{refrowtext}{53.98} & \textcolor{refrowtext}{57.52} & \textcolor{refrowtext}{21.58} & \textcolor{refrowtext}{22.07} & \textcolor{refrowtext}{73.71} & \textcolor{refrowtext}{84.39} & \textcolor{refrowtext}{28.80} & \textcolor{refrowtext}{95.08} \\
\tablegroup{9}{AR, additional training}
ShotStream & 60.88 & 67.56 & 21.95 & 20.01 & 95.21 & 76.61 & 24.44 & 98.21 \\
LongLive-RAG & 55.26 & 63.45 & 21.01 & 18.44 & 77.11 & 76.34 & 13.03 & 63.19 \\
\tablegroup{9}{AR, training-free}
\textbf{Self Forcing} (sliding window) & 59.37 & 65.02 & 21.00 & 18.32 & 76.88 & 81.67 & 13.83 & 41.20 \\
$+\,\infty$-RoPE & 60.44 & 66.67 & 19.78 & 16.90 & 75.96 & 82.46 & 11.78 & 41.54 \\
$+\,$MemRoPE & \second{60.46} & \second{69.19} & 20.26 & 17.41 & \first{77.10} & \second{83.23} & 12.38 & 41.66 \\
$+\,$Deep Forcing & 59.65 & 68.74 & 20.23 & 17.76 & 74.81 & 81.36 & 9.40 & 42.01 \\
$+\,$Echo-Forcing & 58.45 & 66.24 & 20.26 & 17.62 & 76.42 & 82.34 & 11.96 & 48.34 \\
$+\,$IAMFlow & 60.12 & 66.14 & \second{21.19} & \second{18.59} & 73.74 & 82.45 & \second{14.71} & \first{53.38} \\
$+\,$\textbf{\method (Ours)} & \first{60.83} & \first{69.40} & \first{21.55} & \first{18.64} & \second{77.07} & \first{83.69} & \first{16.32} & \second{52.16} \\
\addlinespace[3pt]\cmidrule(lr){1-9}\addlinespace[2pt]
\textbf{LongLive 2.0} (shot sink) & 55.36 & 64.89 & \second{21.23} & \second{20.37} & 84.02 & \second{76.47} & 15.63 & \second{85.28} \\
$+\,\infty$-RoPE & 55.22 & 64.93 & 20.88 & 18.63 & 86.82 & 75.72 & 12.95 & 64.01 \\
$+\,$MemRoPE & \second{55.47} & \second{65.77} & 20.93 & 18.84 & \first{89.03} & 76.43 & 14.07 & 61.90 \\
$+\,$Deep Forcing & 54.15 & 64.85 & 19.64 & 16.91 & 83.87 & 76.01 & 12.53 & 59.44 \\
$+\,$Echo-Forcing & 55.15 & 63.85 & 20.48 & 18.20 & 82.37 & 76.32 & 14.12 & 78.42 \\
$+\,$IAMFlow & 53.77 & 63.74 & 20.54 & 18.12 & 80.41 & 76.27 & \second{16.36} & 68.06 \\
$+\,$\textbf{\method (Ours)} & \first{55.81} & \first{65.95} & \first{22.21} & \first{21.31} & \second{88.90} & \first{77.42} & \first{17.30} & \first{91.35} \\
\bottomrule[0.8pt]
\end{tabularx}
\end{table*}

\method adds a shot-level memory to a frozen AR video generator (\cref{fig:method}).
It makes the two decisions of \cref{sec:intro}: which KV to keep within each shot (\cref{sec:shot_memory,sec:dpc}), and which earlier shots to read for a new prompt (\cref{sec:relation}).
We describe the main design below and provide further technical and implementation details in Appendix~\ref{sec:supp_impl}.

\subsection{Shot Memory Encoding}
\label{sec:bank}
\label{sec:shot_memory}

A shot may be revisited long after its frames have left the local window, so we store each shot as a compact shot memory with two complementary parts (\cref{fig:memory_patterns}).

For shot $j$, the shot memory $\mathcal A[j]=(S_j,D_j)$ holds its shot sink $S_j$, the KV of the first complete frame of the shot, and its diverse tokens $D_j$, at most $C$ KV pairs per layer selected by DPC from the remaining frames.
Both parts keep the original Keys and their paired Values.
The memory is filled during generation: whenever a generated frame leaves the local window, its KV goes to the shot sink if it is the first frame of its shot and to DPC otherwise, in generation order.
Each shot memory therefore has a fixed size regardless of how long the shot runs, and the shot memory bank $\mathcal A$ grows only with the number of shots.

\subsection{Online Diversity-Preserving Compression}
\label{sec:dpc}
\label{sec:analysis}

DPC keeps the diverse tokens spread out in Key space, so that a few tokens cover different states of the shot.
It selects tokens by how different they are from one another, not by their individual attention scores.
Attention-based selection can keep several tokens with similar content, and our multi-shot example shows abrupt frame changes (\cref{fig:analysis}(a)). EMA merging uses fixed update rates within each memory stream, without adapting to visual changes at cuts (\cref{fig:analysis}(b)).
DPC instead keeps original KV pairs and removes the most redundant one whenever the capacity is exceeded, favoring diversity within the retained set over individual token importance~\cite{dhouib2025pact,zhang2026d2pruner}.

\paragraph{Measuring redundancy.}
Consider one shot at one transformer layer, and let $\mathcal D$ denote
its retained non-sink indices. At source position $i$, $(\mathbf k_i,
\mathbf v_i)$ denotes the original multi-head KV pair. We concatenate
the Keys across heads and measure their squared Euclidean distance:
\begin{equation}
  d_{ij}=\|\mathbf k_i-\mathbf k_j\|_2^2.
  \label{eq:dpc_distance}
\end{equation}
Keys determine which Values a later query reads, so tokens with nearby
Keys may carry overlapping information. We use Keys
before rotary position encoding so that the distance reflects content
rather than position, and select positions per layer, shared across
heads, keeping all of their original Keys and Values.

\paragraph{Online selection.}
The closest pair is the most redundant part of the memory, so removing
one of its members keeps the retained Keys spread out. For each incoming
KV pair, we insert $i$ into $\mathcal D$. If
$|\mathcal D|\leq C$, nothing is removed. Otherwise, we find the closest
pair and remove its newer member:
\begin{equation}
  (a,b)=\operatorname*{arg\,min}_{a,b\in\mathcal D,\,a<b}d_{ab},\qquad
  \mathcal D\gets\mathcal D\setminus\{b\}.
\label{eq:dpc_evict}
\end{equation}
Indices follow generation order, so $b$ is the newer member. When
similar content reappears, the earlier copy is kept instead of spending
another slot on the repetition. If $b=i$, the incoming pair is rejected;
otherwise, it replaces a redundant older token. The rule needs no
similarity threshold or attention score, and once the memory is full,
the smallest pairwise Key distance never decreases.

\paragraph{Efficient maintenance.}
Instead of recomputing all pairwise distances after each insertion, a
min-heap $\mathcal Q$ stores, for each retained token, its distance to
its nearest older retained Key. Every pair has one newer endpoint, so
the smallest entry is exactly the token removed by \cref{eq:dpc_evict}
(see the online DPC update procedure in \cref{alg:method}).

\subsection{Text-Guided Retrieval}
\label{sec:relation}
\label{sec:injection}

Text-guided retrieval decides which earlier shots the new prompt should read, using only prompt text.
Visual retrieval returns near-duplicates or requires decoding and VLM scoring (\cref{fig:analysis}(c,d)), whereas prompts already name the subjects and places of each shot, so we select shot IDs from text and read their shot memories directly.

At the start of shot $n$, a text-only LLM receives the current prompt
$p_n$ and completed-shot prompts $\mathcal H=\{(j,p_j):j<n\}$.
It returns $J_n=\llm(p_n,\mathcal H)$, the IDs of earlier shots with
relevant subjects, objects, or locations. For example, the window prompt
in \cref{fig:method}(b) selects earlier window shots. The same selection is
shared across all transformer layers and generation chunks throughout the shot.

The generator reads the shot sinks of all selected shots first, and
the remaining read capacity is divided among their diverse tokens. If a
shot has more diverse tokens than its share, we subsample them uniformly
in generation order. Retrieval thus reads stored KV directly, without
decoding past frames or rerunning DPC on the retrieved memories.

\subsection{Causal Generation and Memory Update}
\label{sec:generation}

The generator itself is unchanged; only its context is extended.
At chunk $t$, $(\mathbf K_t^{\mathrm{loc}},\mathbf V_t^{\mathrm{loc}})$ denotes the recent local KV, while $(\mathbf K_t^{\mathrm{mem}},\mathbf V_t^{\mathrm{mem}})$ contains the retrieved shot sinks and diverse tokens.
We arrange the KV as follows:
\begin{equation}
\begin{aligned}
  \mathbf K_t^{\mathrm{attn}}&=[\mathbf K_t^{\mathrm{mem}};\mathbf K_t^{\mathrm{loc}}],\\
  \mathbf V_t^{\mathrm{attn}}&=[\mathbf V_t^{\mathrm{mem}};\mathbf V_t^{\mathrm{loc}}].
\end{aligned}
\label{eq:context}
\end{equation}
The frozen generator $G_\theta$ uses $(\mathbf K_t^{\mathrm{attn}},\mathbf V_t^{\mathrm{attn}})$ and
$p_n$ in its native denoising steps, with unchanged weights and sampling
schedule (\cref{fig:method}(c)). Following MemRoPE~\cite{kim2026memrope},
we cache unrotated Keys and apply positional encoding only when they are used in attention.

\Cref{alg:method} summarizes the generation loop.
Before each chunk, KV leaving the local window enter the shot memory of their own shot, even after a prompt switch.
$\operatorname{Read}$ returns $(\mathbf K_t^{\mathrm{mem}},\mathbf V_t^{\mathrm{mem}})$ from the selected shots, and \cref{eq:context} combines it with the local KV.
The generated chunk refreshes $(\mathbf K_{t+1}^{\mathrm{loc}},\mathbf V_{t+1}^{\mathrm{loc}})$ for the next step.
When the shot ends, its prompt joins $\mathcal H$ for later selection.

\section{Experiments}
\label{sec:experiments}

\subsection{Setup}
\label{sec:exp_setup}

\paragraph{Baselines.}
We apply \method to Self Forcing~\cite{huang2025selfforcing} and LongLive 2.0~\cite{chen2026longlive2} without updating their weights, and compare it on each backbone with the native model, $\infty$-RoPE~\cite{yesiltepe2026infinityrope}, MemRoPE~\cite{kim2026memrope}, Deep Forcing~\cite{yi2026deepforcing}, Echo-Forcing~\cite{wu2026echoforcing}, and IAMFlow~\cite{liu2026iamflow}.
We also report ShotStream~\cite{luo2026shotstream} and LongLive-RAG~\cite{hu2026longliverag}, which require additional training, and the bidirectional CineTrans~\cite{wu2025cinetrans} and MultiShotMaster~\cite{wang2026multishotmaster} for reference.

\begin{table}[t]
\centering
\caption{\textbf{Single-shot 30\,s generation on VBench-Long}, following MemRoPE on 128 MovieGenBench prompts.
Subj./BG: subject/background consistency; Motion: motion smoothness; Img.: imaging quality.
DPC preserves single-shot generation quality on both evaluated AR backbones.}
\label{tab:single_shot}
\papertablestyle\footnotesize\setlength{\tabcolsep}{2pt}
\begin{tabularx}{\linewidth}{@{}l*{5}{>{\centering\arraybackslash}X}@{}}
\toprule[0.8pt]
Method & Subj. & BG & Motion & Aes. & Img. \\
\midrule
\textbf{Self Forcing} & 96.21 & 95.39 & 98.39 & 56.69 & 63.31 \\
$+\,\infty$-RoPE & 97.32 & 96.38 & 98.59 & 56.78 & 63.93 \\
$+\,$MemRoPE & \second{97.55} & \second{96.73} & 98.62 & \second{57.85} & \first{66.66} \\
$+\,$Echo-Forcing & 96.55 & 95.88 & \second{98.63} & \first{57.87} & 65.09 \\
$+\,$IAMFlow & 96.39 & 95.75 & 98.61 & 56.94 & 63.47 \\
$+\,$\textbf{\method (Ours)} & \first{97.60} & \first{96.83} & \first{98.69} & 57.61 & \second{66.32} \\
\addlinespace[3pt]\cmidrule(lr){1-6}\addlinespace[2pt]
\textbf{LongLive 2.0} & 97.98 & 96.68 & 98.50 & 56.44 & 64.78 \\
$+\,\infty$-RoPE & 98.08 & 96.66 & 98.62 & 56.41 & 64.08 \\
$+\,$MemRoPE & \second{98.10} & \first{96.76} & \first{98.69} & 56.50 & \second{64.84} \\
$+\,$Echo-Forcing & 97.75 & 96.57 & 98.59 & \second{56.51} & 64.24 \\
$+\,$IAMFlow & 97.43 & 96.31 & 98.31 & 56.37 & 64.22 \\
$+\,$\textbf{\method (Ours)} & \first{98.13} & \second{96.72} & \second{98.66} & \first{56.55} & \first{65.02} \\
\bottomrule[0.8pt]
\end{tabularx}
\end{table}

\begin{table}[t]
\centering
\caption{\textbf{Returning-shot evaluation on ST-Bench.} Each returning shot is compared with its earlier reference (Subject and Semantic Cons.) and with its current prompt (Align.). \method recalls earlier subjects and places without sacrificing the current prompt.}
\label{tab:returning_shots}
\papertablestyle\footnotesize\setlength{\tabcolsep}{2pt}
\begin{tabularx}{\linewidth}{@{}l*{3}{>{\centering\arraybackslash}X}@{}}
\toprule[0.8pt]
Method & \makecell{Subject\\Cons.$\uparrow$} & \makecell{Semantic\\Cons.$\uparrow$} & \makecell{Return-shot\\Align.$\uparrow$} \\
\midrule
\textbf{Self Forcing} & 43.25 & 81.79 & 17.74 \\
$+\,\infty$-RoPE & 46.91 & 83.61 & 17.36 \\
$+\,$MemRoPE & \second{54.42} & \second{84.61} & 18.85 \\
$+\,$Deep Forcing & 52.13 & 81.23 & 18.66 \\
$+\,$Echo-Forcing & 51.47 & 84.39 & 18.71 \\
$+\,$IAMFlow & 53.49 & 82.51 & \second{19.27} \\
$+\,$\textbf{\method (Ours)} & \first{56.28} & \first{85.43} & \first{19.74} \\
\addlinespace[3pt]\cmidrule(lr){1-4}\addlinespace[2pt]
\textbf{LongLive 2.0} & 40.04 & \second{75.60} & \second{21.20} \\
$+\,\infty$-RoPE & 39.44 & 74.31 & 19.26 \\
$+\,$MemRoPE & 41.61 & 75.35 & 20.42 \\
$+\,$Deep Forcing & 38.42 & 73.23 & 17.19 \\
$+\,$Echo-Forcing & \second{41.83} & 74.72 & 19.75 \\
$+\,$IAMFlow & 39.45 & 71.85 & 18.14 \\
$+\,$\textbf{\method (Ours)} & \first{42.17} & \first{76.60} & \first{21.53} \\
\bottomrule[0.8pt]
\end{tabularx}
\end{table}

\providecommand{\qualitativewidth}{.98\textwidth}
\begin{figure*}[t]
  \centering
  \includegraphics[width=\qualitativewidth]{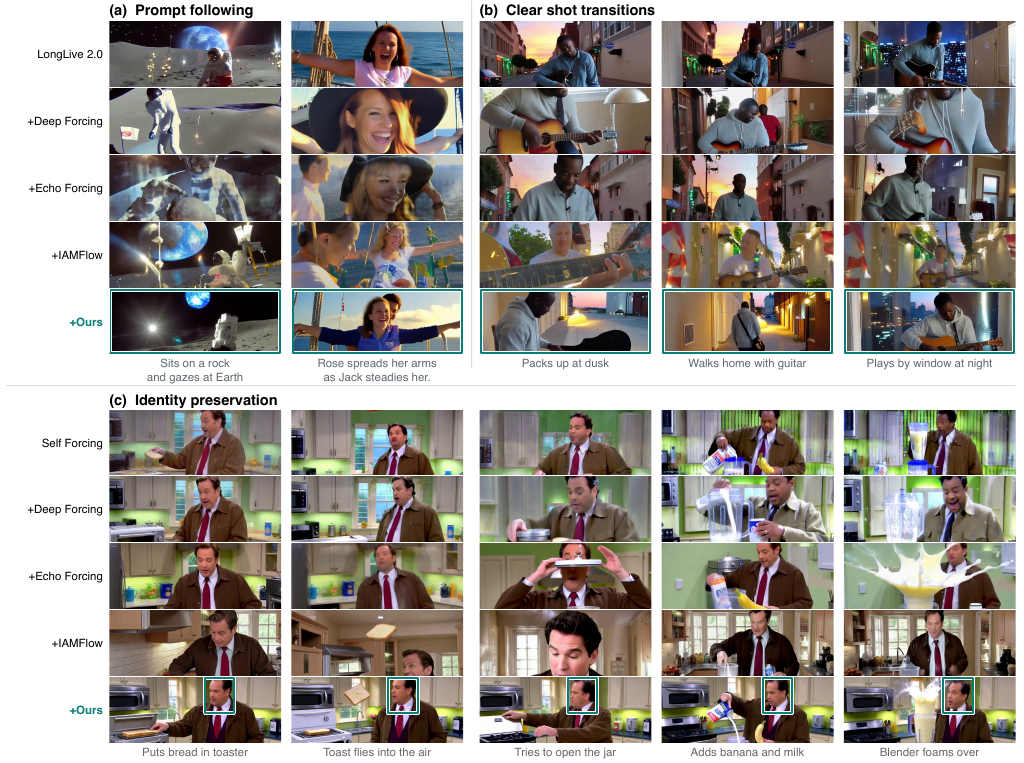}
  \caption{\textbf{Qualitative comparison on LongLive 2.0 (a,b) and Self Forcing (c).}
  Each shot's prompt is given below its column.
  \textbf{(a)} The baselines miss parts of the new prompt, such as sitting on a rock or Jack steadying Rose, whereas \method shows them.
  \textbf{(b)} The baselines keep the guitarist playing, whereas with \method he packs up, walks home, and plays by a window at night.
  \textbf{(c)} The baselines change the protagonist's face from shot to shot, whereas \method keeps it across the kitchen sequence (insets).}
  \label{fig:qualitative}
\end{figure*}

\paragraph{Benchmark and metrics.}
We use ST-Bench~\cite{zhang2025storymem} with the protocols of~\cite{zhang2025storymem,luo2026shotstream}, processing shot prompts in order; the router sees only the current prompt and completed-shot text.
\emph{Quality}: video aesthetics (Aes.) with the LAION predictor of VBench~\cite{huang2024vbench} and video quality with MUSIQ~\cite{ke2021musiq}.
\emph{Prompt following}: ViCLIP~\cite{wang2024internvid} similarity of the whole video to the story overview (Global) and of each shot to its prompt (Shot).
\emph{Consistency}: Intra, the SSIM~\cite{wang2004ssim} between adjacent frames within a shot, and Inter-shot Visual Similarity (IVS), the CLIP~\cite{radford2021clip} similarity between shots, which reflects overall appearance rather than identity.
\emph{Shot transitions}: Semantic Transition Alignment (STA), our CLIP-based diagnostic of whether the visual change between adjacent shots follows the prompt change, and Shot Cut Accuracy (SCA)~\cite{meng2026holocine,luo2026shotstream}, which scores the number and timing of cuts.
For shots that return to an earlier subject or place, we also compare the returning shot with its earlier reference, using DINOv2~\cite{oquab2024dinov2} features of subject crops (Subject Cons.) and CLIP features of the frames (Semantic Cons.), and with its current prompt (Return-shot Align.).
Benchmark and metric details are in Appendix~\ref{sec:supp_bench}.

\subsection{Results}
\label{sec:exp_main}

\paragraph{Multi-shot generation.}
On ST-Bench, \method ranks first or second on all eight metrics among the evaluated training-free methods on both backbones (\cref{tab:main}).
It is also competitive with AR models trained on multi-shot data, with the clearest gains when the prompt changes.
On LongLive 2.0, every other training-free method lowers Global, Shot, and SCA below the native model, whereas \method raises all three, to $22.21$, $21.31$, and $91.35$.
On Self Forcing, it raises SCA from $41.20$ to $52.16$, close to IAMFlow ($53.38$) but without a VLM.
Consistency also improves, with the highest IVS on both backbones and the second-highest Intra.
MemRoPE, which aggregates historical KV through EMA, has the highest Intra but lowers both prompt scores and SCA on LongLive 2.0 (\cref{fig:analysis}(b)), and attention-based Deep Forcing falls below the native model in Intra (\cref{fig:analysis}(a)).
Without additional training, \method with LongLive 2.0 exceeds ShotStream in Global, Shot, and IVS and LongLive-RAG on all eight metrics, while ShotStream, trained on curated multi-shot videos, still leads in quality, Intra, STA, and SCA.
The bidirectional models lead in IVS and STA but fix the number and length of shots before sampling the complete video sequence.

\begin{table}[!tbp]
\centering
\caption{\textbf{Generation efficiency on A6000.}
Approximate end-to-end time for a $120$\,s video; method rows give extra time over Self Forcing.
\ding{51}/\ding{55}: extra GPU needed or not.}
\label{tab:efficiency}
\begin{minipage}{0.94\linewidth}
\centering
\papertablestyle\fontsize{8.5}{10}\selectfont
\setlength{\tabcolsep}{4pt}
\setlength{\aboverulesep}{2pt}
\setlength{\belowrulesep}{2pt}
\renewcommand{\arraystretch}{1.10}
\begin{tabularx}{\linewidth}{X>{\centering\arraybackslash}p{64pt}>{\centering\arraybackslash}p{45pt}}
\toprule[0.8pt]
\multicolumn{3}{p{\dimexpr\linewidth-2\tabcolsep\relax}}{%
\textbf{AR backbone generation}\hfill $\approx 479.9$\,s total} \\
\midrule
\textbf{Method} & \textbf{Extra time (s)}$\downarrow$ & \textbf{Extra GPU} \\
\midrule
$+\,\infty$-RoPE & $\approx 35.8$ & \ding{55} \\
$+\,$MemRoPE & $\approx 36.6$ & \ding{55} \\
$+\,$Deep Forcing & $\approx 48.8$ & \ding{55} \\
$+\,$Echo-Forcing & $\approx 44.4$ & \ding{55} \\
$+\,$IAMFlow & $\approx 148.2$ & \ding{51} \\
\addlinespace[2pt]
$+\,$\method\ (ours) & $\approx 48.3$ & \ding{55} \\
\bottomrule[0.8pt]
\end{tabularx}
\end{minipage}
\end{table}
\begin{table*}[t]
\centering
\caption{\textbf{Ablations} with LongLive 2.0 on ST-Bench. Metrics follow \cref{tab:main}; \ourskey{} marks our default setting.
KD in (a): mean squared nearest-neighbor distance of retained non-sink Keys per Key dimension. Each design choice matters: every alternative lowers most metrics.}
\label{tab:ablation}
\papertablestyle\footnotesize
\setlength{\tabcolsep}{1.2pt}
\setlength{\aboverulesep}{1pt}
\setlength{\belowrulesep}{1pt}
\renewcommand{\arraystretch}{0.98}
\captionsetup[subtable]{skip=2pt,justification=raggedright,singlelinecheck=false,labelfont=bf}
\newsavebox{\ablationCompression}
\newsavebox{\ablationSink}
\newsavebox{\ablationRouting}
\newsavebox{\ablationCapacity}
\newsavebox{\ablationLLM}
\begin{lrbox}{\ablationCompression}
\begin{subtable}[t]{0.4875\textwidth}
\centering
\caption{Within-shot compression.}
\label{tab:ablation_compression}
\begin{tabularx}{\linewidth}{@{}l*{7}{>{\centering\arraybackslash}X}@{}}
\toprule[0.8pt]
Memory & Aes. & Global & Shot & STA & IVS & SCA & KD \\
\midrule
Recent frames & 55.77 & \first{22.25} & 21.06 & \second{17.11} & 76.14 & 82.97 & 0.565 \\
Uniform frames & 55.63 & \second{22.21} & 20.92 & 16.99 & 76.37 & 84.72 & 0.628 \\
Random frames & 55.50 & 22.17 & 21.12 & 17.10 & 76.48 & 85.09 & 0.589 \\
Attention frames & 55.20 & \second{22.21} & 21.05 & 16.74 & 77.17 & 89.25 & 0.549 \\
\midrule
Attention tokens & \second{55.78} & 21.98 & 21.10 & 16.80 & 75.54 & 89.63 & 0.490 \\
EMA tokens & 55.70 & 21.93 & 20.98 & 16.82 & \second{77.28} & 91.12 & 0.431 \\
Density tokens~\cite{zhao2026densitykv} & 55.70 & 22.14 & \second{21.13} & 17.06 & 77.13 & \second{91.21} & \second{0.721} \\
\cellcolor{oursbg}\textbf{DPC (ours)} & \first{55.81} & \second{22.21} & \first{21.31} & \first{17.30} & \first{77.42} & \first{91.35} & \first{0.876} \\
\bottomrule[0.8pt]
\end{tabularx}
\end{subtable}
\end{lrbox}
\begin{lrbox}{\ablationSink}
\begin{subtable}[t]{0.4875\textwidth}
\centering
\caption{Shot sink and diverse tokens.}
\label{tab:ablation_anchor}
\begin{tabularx}{\linewidth}{@{}*{8}{>{\centering\arraybackslash}X}@{}}
\toprule[0.8pt]
Sinks & Div. & Aes. & Global & Shot & STA & IVS & SCA \\
\midrule
1 & \ding{55} & 55.58 & 21.93 & 20.73 & \second{17.14} & 76.67 & 86.12 \\
0 & \ding{51} & \second{55.72} & \second{21.97} & \second{20.91} & 16.39 & 77.34 & \second{91.14} \\
2 & \ding{51} & 54.88 & 21.69 & 20.43 & 17.03 & \first{77.69} & 88.32 \\
\cellcolor{oursbg}\textbf{1} & \cellcolor{oursbg}\ding{51} & \first{55.81} & \first{22.21} & \first{21.31} & \first{17.30} & \second{77.42} & \first{91.35} \\
\bottomrule[0.8pt]
\end{tabularx}
\end{subtable}
\end{lrbox}
\begin{lrbox}{\ablationRouting}
\begin{subtable}[t]{0.4875\textwidth}
\centering
\caption{Shot selection.}
\label{tab:ablation_routing}
\begin{tabularx}{\linewidth}{@{}l*{6}{>{\centering\arraybackslash}X}@{}}
\toprule[0.8pt]
Source / router & Aes. & Global & Shot & STA & IVS & SCA \\
\midrule
No history & 54.01 & 22.07 & 21.01 & 15.89 & 76.03 & 86.32 \\
First shot & 55.48 & 22.01 & \second{21.17} & 16.61 & 76.36 & 88.87 \\
Previous shot & 54.86 & 22.18 & 20.87 & \second{17.27} & 76.58 & 89.62 \\
Random shot & 55.02 & 22.03 & 20.74 & 17.03 & 76.32 & 88.74 \\
All shots & \second{55.65} & \first{22.59} & 20.76 & 16.55 & 76.66 & \second{91.31} \\
\midrule
Text similarity & 55.38 & \second{22.32} & 20.64 & 17.02 & \second{77.03} & 89.40 \\
\cellcolor{oursbg}\textbf{LLM (ours)} & \first{55.81} & 22.21 & \first{21.31} & \first{17.30} & \first{77.42} & \first{91.35} \\
\bottomrule[0.8pt]
\end{tabularx}
\end{subtable}
\end{lrbox}
\begin{lrbox}{\ablationCapacity}
\begin{subtable}[t]{0.4875\textwidth}
\centering
\caption{Diverse-token capacity $C$.}
\label{tab:ablation_capacity}
\begin{tabularx}{\linewidth}{@{}*{7}{>{\centering\arraybackslash}X}@{}}
\toprule[0.8pt]
$C$ & Aes. & Global & Shot & STA & IVS & SCA \\
\midrule
448 & \second{55.75} & \first{22.50} & \second{21.23} & 16.82 & 76.51 & 89.34 \\
896 & 55.66 & 21.95 & 21.01 & \second{17.25} & \first{77.84} & \first{92.24} \\
\cellcolor{oursbg}\textbf{1792} & \first{55.81} & \second{22.21} & \first{21.31} & \first{17.30} & \second{77.42} & \second{91.35} \\
3584 & 55.57 & 22.20 & 21.00 & 17.11 & 76.41 & 89.86 \\
\bottomrule[0.8pt]
\end{tabularx}
\end{subtable}
\unskip
\end{lrbox}
\begin{lrbox}{\ablationLLM}
\begin{subtable}[t]{0.4875\textwidth}
\centering
\caption{Choice of language router.}
\label{tab:ablation_llm}
\begin{tabularx}{\linewidth}{@{}l*{4}{>{\centering\arraybackslash}X}c>{\centering\arraybackslash}X@{}}
\toprule[0.8pt]
LLM & Aes. & Global & Shot & STA & IVS & SCA \\
\midrule
\cellcolor{oursbg}\textbf{Qwen3-4B}~\cite{yang2025qwen3} & \first{55.81} & \first{22.21} & \first{21.31} & \second{17.30} & \first{77.42} & 91.35 \\
SmolLM2-1.7B~\cite{benallal2025smollm2} & 55.52 & 21.79 & \second{20.81} & 17.23 & 76.96 & \second{92.49} \\
Phi-3.5-mini~\cite{microsoft2024phi35mini} & 55.45 & 21.91 & 20.53 & 16.67 & 75.69 & 88.38 \\
Mistral-7B~\cite{mistralai2024mistral03} & \second{55.74} & \second{22.05} & 20.63 & \first{17.37} & \second{77.40} & \first{94.27} \\
\bottomrule[0.8pt]
\end{tabularx}
\end{subtable}
\unskip
\end{lrbox}

\begin{minipage}[t]{0.4875\textwidth}
\usebox{\ablationCompression}\par\vspace{4pt}
\usebox{\ablationRouting}
\end{minipage}\hfill
\begin{minipage}[t]{0.4875\textwidth}
\usebox{\ablationSink}\par\vspace{4pt}
\usebox{\ablationCapacity}\par\vspace{4pt}
\usebox{\ablationLLM}
\end{minipage}
\end{table*}
\paragraph{Single-shot generation.}
\label{sec:exp_single}
The shot memory does not degrade single-shot generation, the setting the backbones were built for (\cref{tab:single_shot}).
In 30\,s single-prompt videos, \method improves all five VBench metrics over the native model on both backbones, most clearly subject and background consistency on Self Forcing ($96.21\to97.60$, $95.39\to96.83$).

\paragraph{Returning shots.}
On both backbones, \method leads all three returning-shot metrics among the evaluated methods (\cref{tab:returning_shots}).
It raises Subject Cons. over the native model from $43.25$ to $56.28$ on Self Forcing and from $40.04$ to $42.17$ on LongLive 2.0.
The current prompt is not sacrificed: on LongLive 2.0, every other training-free method lowers Return-shot Align. below the native model, whereas \method raises it.
The router can select the earlier shot however far back it lies, and that shot's sink supplies a complete view of the subject or place; the advantage holds across the evaluated gaps between shots in the generated stories.

\paragraph{Qualitative results.}
\method follows each new prompt while keeping the subject (\cref{fig:qualitative}).
On LongLive 2.0, the baselines miss parts of new prompts (a) and keep the guitarist playing instead of packing up and walking home (b), in line with their lower Shot and SCA.
On Self Forcing, they change the protagonist's face across shots, whereas \method keeps it in all five shots (c).

\paragraph{Generation efficiency.}
\Cref{tab:efficiency} compares end-to-end runtime for $120$\,s Self Forcing videos on an A6000.
\method adds approximately $48$\,s to the $480$\,s backbone runtime, comparable to Deep Forcing ($49$\,s) and Echo-Forcing ($44$\,s), while IAMFlow adds $148$\,s and requires an extra GPU.

\paragraph{Hour-scale generation.}
Because each shot adds a fixed-size memory, \method sustains a one-hour, 12-shot narrative that keeps its protagonist and setting consistent (\cref{fig:teaser}).
Due to space limits, quantitative and qualitative hour-scale analyses, including computational cost, are in Appendix~\ref{sec:supp_results}.

\subsection{Ablations}
\label{sec:exp_ablation}

\Cref{tab:ablation} varies one factor at a time on LongLive 2.0.

\paragraph{Within-shot compression.}
DPC leads five of six generation metrics in \cref{tab:ablation_compression}.
Every token-level method has a higher SCA than every frame-level one, consistent with redundancy in whole-frame memories.
Among token-level methods, DPC outperforms attention-based selection, EMA merging, and density-based selection~\cite{zhao2026densitykv} on all six metrics.
It also keeps the most separated Keys (KD $0.876$ vs.\ $0.721$ for the next best), whereas attention selection and EMA merging, the failure cases of \cref{fig:analysis}(a,b), keep the least separated ones within the retained token set.

\paragraph{Shot sink and diverse tokens.}
The two parts of a shot memory are complementary (\cref{tab:ablation_anchor}).
Removing either part lowers all six metrics.
Without the diverse tokens, the memory keeps only the first frame of each shot, and SCA drops the most, from $91.35$ to $86.12$; without the shot sink, it lacks a complete frame of each shot, and STA drops the most, from $17.30$ to $16.39$.
A second sink raises only IVS and lowers the other five metrics, so one sink suffices.

\paragraph{Shot selection.}
Reading the right shots matters more than reading more shots (\cref{tab:ablation_routing}).
The LLM router is best on five of the six metrics; every fixed rule (first, previous, or random shot) falls below it on all six, and text-similarity retrieval on five.
Reading no history gives the lowest STA, while reading all shots raises Global but lowers the other five metrics, suggesting that irrelevant shots pull the current shot away from the content of its prompt.

\paragraph{Diverse-token capacity.}
The default capacity gives the most balanced results (\cref{tab:ablation_capacity}).
Other capacities improve at most two metrics and all lower STA, and doubling the capacity lowers all six metrics.

\paragraph{Choice of language router.}
Qwen3-4B performs well among the evaluated routers (\cref{tab:ablation_llm}).
Every alternative lowers both prompt-following scores, including Mistral-7B, which raises only STA and SCA.
We therefore use Qwen3-4B as our default router for historical-shot selection.

\section{Conclusion}
\label{sec:conclusion}

We presented \method, a training-free method for multi-shot narrative generation with pretrained AR video models.
\method stores each shot as a shot sink and diverse tokens selected by DPC, and text-guided retrieval chooses which shot memories each new prompt reads.
On ST-Bench, it improves both backbones and leads all three returning-shot metrics among the evaluated methods.
These results highlight the value of jointly considering memory content and historical-shot relevance for narrative video generation.

\paragraph{Limitations.}
The router sees only prompts and can select the wrong shot for an ambiguous prompt. Our consistency metrics are proxies rather than direct identity checks, and the memory grows linearly with the number of shots.

\appendix
\twocolumn[{\centering\Large\bfseries Appendix\par\vspace{1em}}]

\section{Additional Results and Analysis}
\label{sec:supp_results}
We provide VLM-based evaluation, long-range returning-shot results, and one-hour generation analysis.

\subsection{VLM-as-Judge Evaluation}
\label{sec:supp_vlm_judge}
We use \texttt{gpt-6-sol} as a VLM judge for multi-shot videos generated with LongLive 2.0.
Each shot is represented by its prompt and three frames sampled at $20\%$, $50\%$, and $80\%$ of its duration, shown from left to right.
Method names are hidden, and every video is evaluated with the same instruction.
The judge rates action fulfillment (AF), scene correctness (SC), visual quality (VQ), and aesthetic quality (AE) on a $1$--$5$ scale.

\begingroup
\setlength{\fboxsep}{6pt}
\setlength{\fboxrule}{0.4pt}
\noindent\fcolorbox{black!35}{black!2}{%
\begin{minipage}{\dimexpr\linewidth-2\fboxsep-2\fboxrule\relax}
\fontsize{9}{10.5}\selectfont
\raggedright
\setlength{\parskip}{3pt}
\textcolor{black!75}{\textbf{System prompt.}}\par
You evaluate sampled storyboard frames from one generated multi-shot video.
Method identities are hidden.
Apply the same standards to every video and judge only visible evidence.

Each shot contains three frames sampled at 20\%, 50\%, and 80\% of its duration, ordered left to right, together with its prompt.
Do not infer motion smoothness, flicker frequency, or unseen events from still frames.

Score each dimension from 1 to 5:

\textbf{AF --- Action Fulfillment:}
Visible poses and action states agree with the requested actions.
Do not assume unseen motion.
Use \texttt{null} if no requested action can be assessed.

\textbf{SC --- Scene Correctness:}
The setting matches the current prompt, without unrequested subjects, objects, or backgrounds carried over from other shots.
Allow continuity explicitly requested by the prompts.

\textbf{VQ --- Visual Quality:}
Visual clarity, structural plausibility, and absence of visible distortions or artifacts.

\textbf{AE --- Aesthetic Quality:}
Composition, lighting, and overall visual harmony.

\textbf{Scale:}
1 = severe failure; 2 = poor; 3 = mixed; 4 = good; 5 = excellent.

Weigh assessable shots equally.
Return one integer per dimension for the video; AF may be \texttt{null}.
Do not use tools or external information.
Return JSON only, without explanations or an overall score:

\texttt{\{"AF": integer|null, "SC": integer, "VQ": integer, "AE": integer\}}
\end{minipage}}
\par\endgroup
\smallskip
\begin{table}[H]
\centering
\caption{\textbf{VLM-as-judge evaluation} with LongLive 2.0. Ratings use the original $1$--$5$ scale. \markkey{}.}
\label{tab:vlm_judge}
\papertablestyle\small
\setlength{\tabcolsep}{3pt}
\renewcommand{\arraystretch}{1.08}
\begin{tabularx}{\linewidth}{@{}l*{4}{>{\centering\arraybackslash}X}@{}}
\toprule[0.8pt]
\rowcolor{groupbg}
\textbf{Method} & \textbf{AF}$\uparrow$ & \textbf{SC}$\uparrow$ & \textbf{VQ}$\uparrow$ & \textbf{AE}$\uparrow$ \\
\midrule
\textbf{LongLive 2.0} & \second{2.30} & \second{2.43} & \second{3.70} & \second{3.60} \\
$+\,\infty$-RoPE & 2.10 & 1.83 & 3.57 & 3.47 \\
$+\,$MemRoPE & 2.07 & 1.93 & 3.50 & 3.37 \\
$+\,$Deep Forcing & 1.93 & 1.53 & 3.30 & 3.27 \\
$+\,$Echo-Forcing & 2.10 & 1.80 & 3.30 & 3.23 \\
$+\,$IAMFlow & 2.00 & 1.50 & 2.70 & 2.87 \\
\addlinespace[2pt]
$+\,$\textbf{\method (Ours)} & \first{2.37} & \first{2.57} & \first{3.90} & \first{3.80} \\
\bottomrule[0.8pt]
\end{tabularx}
\end{table}

\Cref{tab:vlm_judge} summarizes the video-level storyboard ratings.
\method scores highest on all four dimensions in this comparison.
The higher ratings cover prompt adherence (AF and SC) and visual appearance (VQ and AE) in the sampled storyboard frames.

\subsection{Long-Range Returning Shots}
\label{sec:supp_long_range}
\begin{figure}[H]
  \centering
  \captionsetup{skip=1.5pt}
  \includegraphics[width=\linewidth]{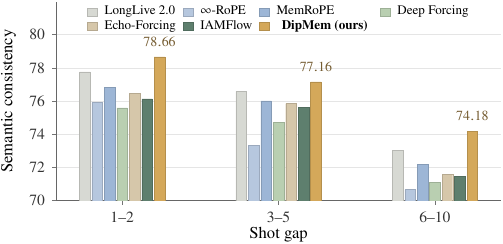}
  \caption{\textbf{Long-range returning-shot evaluation.}
  All methods use LongLive 2.0.}
  \label{fig:long_range_returning}
\end{figure}

Returning to earlier content after more intervening shots places greater demands on historical memory and shot selection.
We evaluate returning-shot semantic consistency as the gap between the reference and returning shots increases.
On LongLive 2.0, we group existing historical--returning pairs by gaps of $1$--$2$, $3$--$5$, and $6$--$10$ shots (\cref{fig:long_range_returning}).

\method achieves the highest returning-shot semantic consistency in all three intervals: $78.66$, $77.16$, and $74.18$.
At the largest gap, it exceeds the native backbone's $73.02$ by $1.16$ points.
Its lead over the evaluated baselines is maintained across all three gap intervals.

\begin{table*}[t]
\centering
\newsavebox{\hourScaleRuntimePanel}
\begin{lrbox}{\hourScaleRuntimePanel}
\begin{minipage}[t]{0.48\textwidth}
\vspace{0pt}
\begingroup
\centering
\caption{\textbf{Hour-scale generation time on A6000.}
Approximate end-to-end runtime for a $60$\,min video with LongLive 2.0 (5B).}
\label{tab:hour_scale_runtime}
\begin{minipage}{0.94\linewidth}
\centering
\papertablestyle\fontsize{8.5}{10}\selectfont
\setlength{\tabcolsep}{4pt}
\setlength{\aboverulesep}{2pt}
\setlength{\belowrulesep}{2pt}
\renewcommand{\arraystretch}{1.10}
\begin{tabularx}{\linewidth}{X>{\centering\arraybackslash}p{78pt}}
\toprule[0.8pt]
\textbf{Method} & \textbf{Runtime (h)}$\downarrow$ \\
\midrule
$\infty$-RoPE & $\approx 22.0$ \\
MemRoPE & $\approx 22.3$ \\
Echo-Forcing & $\approx 23.7$ \\
\addlinespace[2pt]
\method\ (ours) & $\approx 23.6$ \\
\bottomrule[0.8pt]
\end{tabularx}
\end{minipage}
\endgroup

\end{minipage}
\end{lrbox}
\caption{\textbf{One-hour narrative generation} on $10$ randomly selected cases with LongLive 2.0. Metrics follow \cref{tab:main}. \markkey{}.}
\label{tab:hour_scale_comparison}
\papertablestyle\footnotesize\setlength{\tabcolsep}{3pt}
\begin{tabularx}{\linewidth}{@{}l*{8}{>{\centering\arraybackslash}X}@{}}
\toprule[0.8pt]
\multirow{2}{*}{Method} & \multicolumn{2}{c}{Quality} & \multicolumn{2}{c}{Prompt following} & \multicolumn{2}{c}{Consistency} & \multicolumn{2}{c}{Shot transition} \\
\cmidrule(lr){2-3}\cmidrule(lr){4-5}\cmidrule(lr){6-7}\cmidrule(lr){8-9}
& Aes. & MUSIQ & Global & Shot & Intra & IVS & STA & SCA \\
\midrule
$\infty$-RoPE & 48.97 & 63.86 & 19.50 & 20.82 & \second{87.98} & 84.03 & 14.31 & 44.53 \\
MemRoPE & \second{49.41} & \second{64.88} & 19.57 & 20.55 & 87.95 & 83.15 & \second{14.79} & 58.29 \\
Echo-Forcing & 47.53 & 62.50 & \second{19.83} & \second{20.92} & 87.63 & \second{84.29} & 13.66 & \second{60.27} \\
\addlinespace[2pt]
\textbf{\method (Ours)} & \first{50.93} & \first{64.99} & \first{20.24} & \first{21.82} & \first{88.06} & \first{84.88} & \first{15.41} & \first{63.11} \\
\bottomrule[0.8pt]
\end{tabularx}
\par\vspace{8pt}
\normalsize
\usebox{\hourScaleRuntimePanel}\hfill
\begin{minipage}[t]{0.48\textwidth}
\vspace{0pt}
\paragraph{Generation time.}
We measure end-to-end runtime with LongLive 2.0 (5B) on A6000 hardware (\cref{tab:hour_scale_runtime}).
The recorded runtime for \method is $\approx 23.6$\,h for a one-hour video, close to Echo-Forcing ($\approx 23.7$\,h).
Timing includes LLM routing and the full generation and output pipeline, excluding initial model loading.
Runtimes follow the same timing convention and are rounded to one decimal place.
\end{minipage}
\end{table*}

\begin{figure*}[t]
  \centering
  \includegraphics[width=\textwidth,height=0.89\textheight,keepaspectratio]{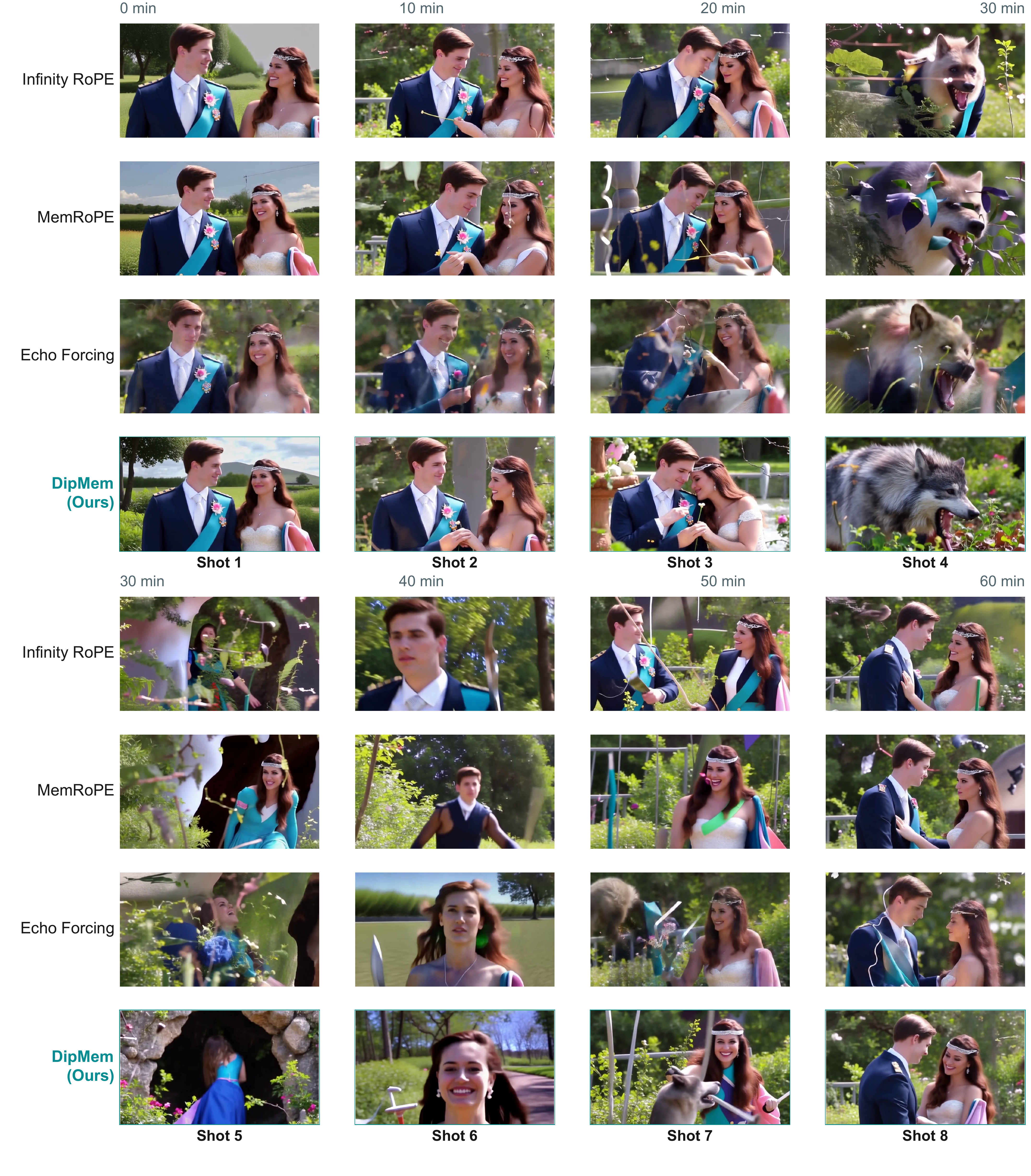}
  \caption{\textbf{One-hour narrative generation with LongLive 2.0.}
  Selected shots from the same narrative; Shot $8$ returns to the wedding scene in the opening shots.}
  \label{fig:hour_scale_analysis}
\end{figure*}

\subsection{Hour-Scale Generation Analysis}
\label{sec:supp_hour_scale_analysis}
\paragraph{Evaluation setting.}
We use LongLive 2.0 as the backbone for the hour-scale experiments.
In our setup, the native backbone, Deep Forcing, and IAMFlow do not natively support one-hour generation.
We therefore compare $\infty$-RoPE, MemRoPE, Echo-Forcing, and \method in the runtime and quantitative evaluations below.

\paragraph{Quantitative evaluation.}
We randomly select $10$ stories from ST-Bench and generate a one-hour video for each with LongLive 2.0.
Each story contains $8$--$12$ shots; we divide the one-hour duration equally among its shots and retain their prompt order.
\Cref{tab:hour_scale_comparison} compares the methods using the eight metrics in \cref{tab:main}.
\method obtains the highest scores on all eight metrics among the evaluated methods.
It achieves an aesthetic score of $50.93$ and SCA of $63.11$, exceeding the strongest competing result on each metric by $1.52$ and $2.84$ points, respectively.
These are video-level aggregate scores over the one-hour sequences.

\paragraph{Qualitative comparison.}
\Cref{fig:hour_scale_analysis} compares selected shots from one-hour videos generated with LongLive 2.0.
The opening shots establish a couple whose wedding scene returns in Shot $8$, after several changes in subject and setting.
In the shown example, baselines exhibit distortions in intermediate shots, while \method preserves recognizable content and the couple's appearance in the returning wedding scene.

\section{Additional Method Details}
\label{sec:supp_impl}

\subsection{Shot Memory Update}
\label{sec:supp_memory_update}
At each attention layer, $\mathcal A[j]=(S_j,D_j)$ stores shot $j$'s original KV: a complete-frame sink $S_j$ and at most $C$ non-sink pairs $D_j$.
Its prompt $p_j$ is stored alongside.
Selection is independent across layers and shared across heads, without feature averaging.
Both backbones use the DPC settings selected in our ablations, with a capacity of $C=1792$ non-sink KV pairs per shot and layer.
Generation and local-cache settings follow the native configuration of each backbone~\cite{huang2025selfforcing,chen2026longlive2}.

\paragraph{Writing and reading.}
When fully generated frames leave the local window, their KV enter the record of their source shot, even after a prompt switch.
The first complete latent frame of each shot is retained as its sink and excluded from DPC.
Subsequent frames supply candidates in generation order, preserving the original Key--Value correspondence.
For retrieval, we read the selected shot sinks first and divide the remaining read capacity among their diverse tokens, redistributing unused shares.
Within an overfull share, tokens are sampled uniformly in source order.
The retrieved KV form $(\mathbf K_t^{\mathrm{mem}},\mathbf V_t^{\mathrm{mem}})$ and are combined with local KV as in \cref{eq:context}.
We store unrotated Keys and assign positional coordinates at attention time using Online RoPE Indexing~\cite{kim2026memrope}.

\subsection{Efficient Online DPC}
\label{sec:supp_online_dpc}
DPC must identify the closest pair whenever an insertion exceeds capacity.
Searching all pairs from scratch repeats comparisons between unchanged Keys.
We instead maintain each retained token's nearest older neighbor and use a min-heap $\mathcal Q$ to identify the closest pair.
Below, $\mathcal D$ and $d_{ij}$ follow \cref{eq:dpc_distance} for one shot and layer.

\paragraph{Nearest older neighbors.}
For each retained index $i$ with an older retained neighbor, we define
\begin{equation}
  n(i)=\operatorname*{arg\,min}_{j\in\mathcal D,\,j<i}d_{ij},
  \qquad \delta_i=d_{i,n(i)}.
  \label{eq:supp_older_neighbor}
\end{equation}
If no older token exists, we set $\delta_i=+\infty$ and omit its heap entry.
For $|\mathcal D|\geq2$, each unordered pair has exactly one newer endpoint, giving
\begin{equation}
  \min_{a,b\in\mathcal D,\,a<b}d_{ab}
  =\min_{i\in\mathcal D}\delta_i.
  \label{eq:supp_heap_minimum}
\end{equation}
The minimum valid heap entry identifies the newer endpoint to evict.
Insertion only requires the incoming token's nearest older neighbor; existing records remain unchanged.
Overflow either rejects the incoming token or replaces a redundant stored token.
Ties prefer the larger newer index, followed by the smaller older index.

\paragraph{Online maintenance.}
Deleting a token can change the nearest older neighbor of surviving tokens that referenced it.
For each affected token, we update its nearest surviving older neighbor and refresh its entry in $\mathcal Q$.
Other neighbor relations remain unchanged.
This maintains \cref{eq:supp_heap_minimum} without repeating the full closest-pair search after every update.

\paragraph{Efficient execution.}
Distance computation and memory selection have different dependencies.
The GPU compares incoming Keys with retained Keys in parallel, while distances between retained tokens are reused.
The CPU maintains the neighbor relations and min-heap, processing candidates in generation order because each eviction changes the set available to the next candidate.
This division reduces repeated distance computation while preserving the online selection rule.

\paragraph{Computational cost.}
For Key dimension $d$, finding an incoming token's nearest older neighbor requires at most $C$ comparisons, or $O(Cd)$ distance computation.
An eviction may require additional searches for affected tokens, so this is not an unconditional bound on the complete update.
The retained KV occupy $O(Cd)$ space per shot and layer for comparable Key and Value dimensions; the archive grows with shot count.

\paragraph{Separation after an update.}
Under the closest-pair eviction rule, let $\delta$ denote the minimum pairwise Key distance of a full memory ($C\geq2$).
If the incoming token is evicted, the memory is unchanged.
Otherwise, the closest pair is an old pair, so all distances involving the incoming Key are at least $\delta$.
Surviving old pairs also have distances at least $\delta$, proving that the updated minimum cannot decrease.

\subsection{Router Prompt}
\label{sec:supp_router_prompt}
Qwen3-4B~\cite{yang2025qwen3} selects relevant historical shots at each shot boundary, with the decision shared across layers and chunks.
The first shot skips routing; the router sees neither generated frames nor future prompts.
The full routing prompt is given below; ``past shot summaries'' refers to prompt-derived text records of completed shots.

\begingroup
\setlength{\fboxsep}{6pt}
\setlength{\fboxrule}{0.4pt}
\noindent\fcolorbox{black!35}{black!2}{%
\begin{minipage}{\dimexpr\linewidth-2\fboxsep-2\fboxrule\relax}
\fontsize{9}{10.5}\selectfont
\raggedright
\setlength{\parskip}{3pt}
\textcolor{black!75}{\textbf{Router prompt.}}\par
You route visual memory for autoregressive multi-shot video.
Given only the CURRENT shot prompt and PAST shot summaries, return JSON only: \texttt{\{"retrieve\_shots":[integer IDs]\}}.

Select up to 2 past shots that best preserve recurring named people, objects, or locations in the current shot.
Prefer distinct useful sources rather than two near-duplicates.

If the current shot has no clear returning entity, return an empty list.
Never select the current or future shot.
Do not explain.
\end{minipage}}
\par\endgroup
\smallskip

The current prompt $p_n$ and completed-shot prompt-derived records $\mathcal H$ yield selected IDs $J_n$.
We read their KV directly, without decoding past frames; empty selections read no historical memory.

\section{Details of Benchmark and Metrics}
\label{sec:supp_bench}

\subsection{Evaluation Protocol}
\paragraph{Multi-shot generation.}
We follow the evaluation setting of ST-Bench~\cite{zhang2025storymem}.
Each story provides a variable-length sequence of shot prompts.
We evaluate all stories, processing their shot prompts in order.
The router sees only the current prompt and completed-shot text; the overview is used for evaluation.
\Cref{tab:stbench_example} provides all eight shot prompts for an example story.
\begin{table*}[t]
\centering
\caption{\textbf{ST-Bench example: The Street Musician}. Complete shot prompts.}
\label{tab:stbench_example}
\fontsize{9.5}{11.2}\selectfont
\setlength{\tabcolsep}{7pt}
\renewcommand{\arraystretch}{1.08}
\begin{tabularx}{\textwidth}{>{\centering\arraybackslash}p{30pt}>{\raggedright\arraybackslash}X}
\toprule[0.9pt]
\rowcolor{oursbg}
\textbf{Shot} & \textbf{Prompt} \\
\midrule
\textbf{1} & Early morning in a small apartment. A black man in his 30s, wearing a simple gray hoodie and jeans, carefully opens an old guitar case on his small table. The room is lit by soft morning light from the window, filled with warm, earthy tones. Medium shot focusing on his calm expression as he tunes the strings. \\
\addlinespace[3pt]
\textbf{2} & He stands by the window, strumming softly, looking out at the awakening city streets below. The sound of the strings fills the quiet air. Gentle camera pan from the window view to his face, capturing a sense of peace and purpose before he heads out. \\
\addlinespace[3pt]
\textbf{3} & The man sets up on a busy city corner, placing his guitar case open on the ground. People pass by --- some glance, others hurry. He sits on a small stool and begins playing. Wide shot with bustling urban background and sunlight reflecting off buildings. \\
\addlinespace[3pt]
\textbf{4} & A little girl in a red coat stops to watch him play, her eyes wide with curiosity. The man smiles warmly, slightly nodding to her as he continues strumming. Smooth transition from previous shot; handheld camera capturing the authenticity of the moment. \\
\addlinespace[3pt]
\textbf{5} & Close-up of the man's hands moving gracefully on the guitar strings, the rhythm blending with the ambient city sounds. The sunlight flickers across the instrument, symbolizing hope. Shallow focus emphasizing texture and emotion. \\
\addlinespace[3pt]
\textbf{6} & As the day ends, the street grows quieter. The man packs up his guitar, pausing to look at the coins in his case --- not much, but enough to bring a faint smile. The sky turns orange and pink above the buildings. Medium-wide shot with gentle dolly back. \\
\addlinespace[3pt]
\textbf{7} & He walks home through narrow alleys lit by warm streetlights, guitar slung over his shoulder. His steps are slow but peaceful, matching the fading hum of the city. Smooth continuation from last frame with soft ambient background. \\
\addlinespace[3pt]
\textbf{8} & At night, back in his apartment, he sits by the window again, softly playing the guitar under a dim lamp. The camera slowly zooms out through the window, showing the city glowing beyond. The mood is calm and introspective, ending on a gentle fade to black. \\
\bottomrule[0.9pt]
\end{tabularx}
\end{table*}

\paragraph{Single-shot generation.}
We evaluate DPC on $30$\,s single-prompt videos using $128$ MovieGenBench prompts and VBench-Long metrics (\cref{tab:single_shot}).
In this setting, the generator reads the current shot's sink and DPC tokens together with its local KV, without historical-shot routing.
The VBench-Long metrics include DINO-based subject consistency, CLIP-based background consistency, motion smoothness from frame interpolation, aesthetic quality, and imaging quality~\cite{huang2024vbench}.

\paragraph{Timing protocol.}
The $120$\,s comparison in \cref{tab:efficiency} includes online LLM routing in \method's end-to-end runtime.
Method rows report additional time over the AR backbone generation time.

\subsection{Multi-Shot Metrics}

For the metrics below, scores are displayed multiplied by $100$, except MUSIQ and KD, which retain their original scales. Scaled cosine scores are not percentage accuracies.

\paragraph{Video aesthetics (Aes.).}
We assess visual appeal with the LAION aesthetic predictor adopted in VBench.

\paragraph{Video quality (MUSIQ).}
MUSIQ~\cite{ke2021musiq} evaluates the perceptual image quality of generated frames without reference images.

\paragraph{Global prompt following (Global).}
We compute ViCLIP~\cite{wang2024internvid} cosine similarity between the complete generated video and the story overview.

\paragraph{Shot prompt following (Shot).}
We compute ViCLIP cosine similarity between each generated shot and its corresponding prompt.

\paragraph{Intra-shot consistency (Intra).}
We measure structural stability using SSIM~\cite{wang2004ssim} between adjacent frames sampled at $4$\,Hz, approximately $0.25$\,s apart, within each shot.
Pairs across shot boundaries are excluded.

\paragraph{Inter-shot visual similarity (IVS).}
For a story with $S\geq2$ shots, let $f_i$ denote the normalized CLIP~\cite{radford2021clip} visual feature aggregated from sampled full frames of shot $i$.
We average the normalized frame features and normalize the resulting shot feature.
IVS averages cosine similarity over all unordered shot pairs:
\begin{equation}
  \mathrm{IVS}=\frac{2}{S(S-1)}\sum_{1\leq i<j\leq S}
  \operatorname{cos}(f_i,f_j).
  \label{eq:metric_ivs}
\end{equation}
This score reflects shared content, backgrounds, and style, rather than subject identity alone.

\begin{samepage}
\paragraph{Semantic transition alignment (STA).}
Let $g_i$ be the CLIP text feature of the full prompt for shot $i$.
We compute:
\begin{equation}
  \mathrm{STA}=\frac{1}{S-1}\sum_{i=1}^{S-1}
  \operatorname{cos}(f_{i+1}-f_i,\,g_{i+1}-g_i).
  \label{eq:metric_sta}
\end{equation}
Higher STA indicates that the direction of visual change better matches the semantic change between successive prompts.
\end{samepage}

\paragraph{Shot cut accuracy (SCA).}
SCA~\cite{luo2026shotstream} compares detected cuts with the requested shot boundaries in the input sequence.
It accounts for missing or additional cuts and deviations in their temporal positions.

\paragraph{Key diversity (KD).}
We measure the mean squared nearest-neighbor distance among retained, unrotated non-sink Keys within each memory bank, divided by the Key dimension (\cref{tab:ablation_compression}).
Higher KD indicates greater separation among retained Keys.

\subsection{Returning-Shot Metrics}
We use \texttt{gpt-6-sol} to select historical--returning shot pairs from existing sequences.
The resulting shot pairs are shared across all methods.
The first two metrics compare each pair; the third measures alignment with the returning shot's current prompt (\cref{tab:returning_shots}).
We average within each story, then equally over valid stories.

\paragraph{Subject consistency (Subject Cons.).}
We sample frames at $10\%$, $30\%$, $50\%$, $70\%$, and $90\%$ of each shot, crop subjects with YOLO, and extract normalized DINOv2~\cite{oquab2024dinov2} features.
For each matched subject, we average cosine similarity over all valid historical--returning crop pairs.
We include only successful detections with unambiguous subject correspondence, using a common valid subject-pair subset across methods in the same group.

\paragraph{Semantic consistency (Semantic Cons.).}
We uniformly sample $12$ full frames per shot and extract normalized CLIP ViT-B/32 features.
We average the frame features, normalize the resulting shot feature, and compute cosine similarity between the historical and returning shots.
This is the same shot-feature comparison used by IVS, applied to historical--returning pairs.
Each pair is counted once, even when it has multiple subject or scene labels.

\paragraph{Return-shot alignment (Return-shot Align.).}
For each returning shot, ViCLIP encodes $8$ uniformly sampled frames and its current prompt.
We compute cosine similarity between normalized features, counting each returning shot once.


\clearpage
{\small

\begin{thebibliography}{131}
\providecommand{\natexlab}[1]{#1}
\providecommand{\url}[1]{\texttt{#1}}
\expandafter\ifx\csname urlstyle\endcsname\relax
  \providecommand{\doi}[1]{doi: #1}\else
  \providecommand{\doi}{doi: \begingroup \urlstyle{rm}\Url}\fi

\bibitem[Alvar et~al.(2025)Alvar, Singh, Akbari, and Zhang]{alvar2025divprune}
Saeed~Ranjbar Alvar, Gursimran Singh, Mohammad Akbari, and Yong Zhang.
\newblock {DivPrune}: Diversity-based visual token pruning for large multimodal
  models.
\newblock In \emph{Proceedings of the IEEE/CVF Conference on Computer Vision
  and Pattern Recognition}, 2025.

\bibitem[An et~al.(2026)An, Jia, Qiu, Zhou, Huang, Liu, Ren, Kahatapitiya, Liu,
  He, Zhang, Xiang, Yang, Belongie, and Xie]{an2026onestory}
Zhaochong An, Menglin Jia, Haonan Qiu, Zijian Zhou, Xiaoke Huang, Zhiheng Liu,
  Weiming Ren, Kumara Kahatapitiya, Ding Liu, Sen He, Chenyang Zhang, Tao
  Xiang, Fanny Yang, Serge Belongie, and Tian Xie.
\newblock {OneStory}: Coherent multi-shot video generation with adaptive
  memory.
\newblock In \emph{Proceedings of the IEEE/CVF Conference on Computer Vision
  and Pattern Recognition}, 2026.

\bibitem[Bansal et~al.(2024)Bansal, Bitton, Yarom, Szpektor, Grover, and
  Chang]{bansal2024talc}
Hritik Bansal, Yonatan Bitton, Michal Yarom, Idan Szpektor, Aditya Grover, and
  Kai-Wei Chang.
\newblock {TALC}: Time-aligned captions for multi-scene text-to-video
  generation.
\newblock \emph{arXiv preprint arXiv:2405.04682}, 2024.

\bibitem[Ben~Allal et~al.(2025)Ben~Allal, Lozhkov, Bakouch,
  Mart{\'i}n~Bl{\'a}zquez, Penedo, Tunstall, Marafioti, Kydl{\'i}{\v{c}}ek,
  Piqueres~Lajar{\'i}n, Srivastav, Lochner, Fahlgren, Nguyen, Fourrier,
  Burtenshaw, Larcher, Zhao, Zakka, Morlon, Raffel, von Werra, and
  Wolf]{benallal2025smollm2}
Loubna Ben~Allal, Anton Lozhkov, Elie Bakouch, Gabriel Mart{\'i}n~Bl{\'a}zquez,
  Guilherme Penedo, Lewis Tunstall, Andr{\'e}s Marafioti, Hynek
  Kydl{\'i}{\v{c}}ek, Agust{\'i}n Piqueres~Lajar{\'i}n, Vaibhav Srivastav,
  Joshua Lochner, Caleb Fahlgren, Xuan-Son Nguyen, Cl{\'e}mentine Fourrier, Ben
  Burtenshaw, Hugo Larcher, Haojun Zhao, Cyril Zakka, Mathieu Morlon, Colin
  Raffel, Leandro von Werra, and Thomas Wolf.
\newblock {SmolLM2}: When smol goes big -- data-centric training of a small
  language model.
\newblock \emph{arXiv preprint arXiv:2502.02737}, 2025.

\bibitem[Cai et~al.(2025{\natexlab{a}})Cai, Cun, Li, Liu, Zhang, Zhang, Shan,
  and Yue]{cai2025ditctrl}
Minghong Cai, Xiaodong Cun, Xiaoyu Li, Wenze Liu, Zhaoyang Zhang, Yong Zhang,
  Ying Shan, and Xiangyu Yue.
\newblock {DiTCtrl}: Exploring attention control in multi-modal diffusion
  transformer for tuning-free multi-prompt longer video generation.
\newblock In \emph{Proceedings of the IEEE/CVF Conference on Computer Vision
  and Pattern Recognition}, 2025{\natexlab{a}}.

\bibitem[Cai et~al.(2026)Cai, Zhang, Liu, Lin, Zhang, Mo, Ma, Zheng, Huang,
  Liu, and Zhang]{cai2026focusedforcing}
Peiliang Cai, Evelyn Zhang, Jiacheng Liu, Hao Lin, Ruiqi Zhang, Weile Mo, Yue
  Ma, Shikang Zheng, Jiehang Huang, Dongrui Liu, and Linfeng Zhang.
\newblock Focused forcing: Content-aware per-frame {KV} selection for efficient
  autoregressive video diffusion.
\newblock \emph{arXiv preprint arXiv:2605.18346}, 2026.

\bibitem[Cai et~al.(2025{\natexlab{b}})Cai, Yang, Zhang, Guo, Xiao, Yang, Xu,
  Yang, Yuille, Guibas, Agrawala, Jiang, and Wetzstein]{cai2025moc}
Shengqu Cai, Ceyuan Yang, Lvmin Zhang, Yuwei Guo, Junfei Xiao, Ziyan Yang,
  Yinghao Xu, Zhenheng Yang, Alan Yuille, Leonidas Guibas, Maneesh Agrawala, Lu
  Jiang, and Gordon Wetzstein.
\newblock Mixture of contexts for long video generation.
\newblock \emph{arXiv preprint arXiv:2508.21058}, 2025{\natexlab{b}}.

\bibitem[Cai et~al.(2024)Cai, Zhang, Gao, Liu, Li, Liu, Lu, Xiong, Dong, Hu,
  and Xiao]{cai2024pyramidkv}
Zefan Cai, Yichi Zhang, Bofei Gao, Yuliang Liu, Yucheng Li, Tianyu Liu, Keming
  Lu, Wayne Xiong, Yue Dong, Junjie Hu, and Wen Xiao.
\newblock {PyramidKV}: Dynamic {KV} cache compression based on pyramidal
  information funneling.
\newblock \emph{arXiv preprint arXiv:2406.02069}, 2024.

\bibitem[Carbonell and Goldstein(1998)]{carbonell1998mmr}
Jaime Carbonell and Jade Goldstein.
\newblock The use of {MMR}, diversity-based reranking for reordering documents
  and producing summaries.
\newblock In \emph{Proceedings of the 21st Annual International ACM SIGIR
  Conference on Research and Development in Information Retrieval}, pages
  335--336, 1998.

\bibitem[Chen et~al.(2024)Chen, Mart{\'\i}~Mons{\'o}, Du, Simchowitz, Tedrake,
  and Sitzmann]{chen2024diffusionforcing}
Boyuan Chen, Diego Mart{\'\i}~Mons{\'o}, Yilun Du, Max Simchowitz, Russ
  Tedrake, and Vincent Sitzmann.
\newblock Diffusion forcing: Next-token prediction meets full-sequence
  diffusion.
\newblock In \emph{Advances in Neural Information Processing Systems}, 2024.

\bibitem[Chen et~al.(2025)Chen, Lin, Yang, Lin, Zhu, Fan, Zhang, Chen, Chen,
  Ma, et~al.]{chen2025skyreelsv2}
Guibin Chen, Dixuan Lin, Jiangping Yang, Chunze Lin, Junchen Zhu, Mingyuan Fan,
  Hao Zhang, Sheng Chen, Zheng Chen, Chengcheng Ma, et~al.
\newblock {SkyReels-V2}: Infinite-length film generative model.
\newblock \emph{arXiv preprint arXiv:2504.13074}, 2025.

\bibitem[Chen et~al.(2026{\natexlab{a}})Chen, Guo, Lan, Shu, Zhang, Hu, Yao,
  Zhang, Zhang, Rao, et~al.]{chen2026pastframes}
Harold~Haodong Chen, Rongjin Guo, Disen Lan, Wen-Jie Shu, Hongfei Zhang, Hanzhe
  Hu, Shengtao Yao, Zixin Zhang, Guibin Zhang, Zhefan Rao, et~al.
\newblock The past frames the future: Memory for autoregressive video
  generation.
\newblock \emph{arXiv preprint arXiv:2609.28466}, 2026{\natexlab{a}}.

\bibitem[Chen et~al.(2026{\natexlab{b}})Chen, Bai, Hu, Xue, and
  Xu]{chen2026groundedforcing}
Jintao Chen, Chengyu Bai, Junjun Hu, Xinda Xue, and Mu Xu.
\newblock Grounded forcing: Bridging time-independent semantics and proximal
  dynamics in autoregressive video synthesis.
\newblock \emph{arXiv preprint arXiv:2604.06939}, 2026{\natexlab{b}}.

\bibitem[Chen et~al.(2026{\natexlab{c}})Chen, Tang, Zhao, Li, Luo, Zheng, Yang,
  Luo, and Chen]{chen2026pyramidforcing}
Jiayu Chen, Junbei Tang, Wenbiao Zhao, Maoliang Li, Jiayi Luo, Zihao Zheng,
  Jiawei Yang, Guojie Luo, and Xiang Chen.
\newblock Pyramid forcing: Head-aware pyramid {KV} cache policy for
  high-quality long video generation.
\newblock \emph{arXiv preprint arXiv:2605.13111}, 2026{\natexlab{c}}.

\bibitem[Chen et~al.(2026{\natexlab{d}})Chen, Wang, Huang, Yang, Zhang, Xiao,
  Chu, Mao, Hu, Liu, Zhao, Mao, Chen, Xie, Qi, and Han]{chen2026longlive2}
Yukang Chen, Luozhou Wang, Wei Huang, Shuai Yang, Bohan Zhang, Yicheng Xiao,
  Ruihang Chu, Weian Mao, Qixin Hu, Shaoteng Liu, Yuyang Zhao, Huizi Mao,
  Ying-Cong Chen, Enze Xie, Xiaojuan Qi, and Song Han.
\newblock {LongLive-2.0}: An {NVFP4} parallel infrastructure for long video
  generation.
\newblock \emph{arXiv preprint arXiv:2605.18739}, 2026{\natexlab{d}}.

\bibitem[Cui et~al.(2025)Cui, Wu, Li, Yang, Li, Wang, Bai, Ban, and
  Hsieh]{cui2025selfforcingpp}
Justin Cui, Jie Wu, Ming Li, Tao Yang, Xiaojie Li, Rui Wang, Andrew Bai,
  Yuanhao Ban, and Cho-Jui Hsieh.
\newblock Self-forcing++: Towards minute-scale high-quality video generation.
\newblock \emph{arXiv preprint arXiv:2510.02283}, 2025.

\bibitem[Dalal et~al.(2025)Dalal, Koceja, Xu, Zhao, Han, Cheung, Kautz, Choi,
  Sun, and Wang]{dalal2025tttvideo}
Karan Dalal, Daniel Koceja, Jiarui Xu, Yue Zhao, Shihao Han, Ka~Chun Cheung,
  Jan Kautz, Yejin Choi, Yu Sun, and Xiaolong Wang.
\newblock One-minute video generation with test-time training.
\newblock In \emph{Proceedings of the IEEE/CVF Conference on Computer Vision
  and Pattern Recognition}, pages 17702--17711, 2025.

\bibitem[Deng et~al.(2025)Deng, Pan, Diao, Luo, Cui, Lu, Shan, Qi, and
  Wang]{deng2025nova}
Haoge Deng, Ting Pan, Haiwen Diao, Zhengxiong Luo, Yufeng Cui, Huchuan Lu,
  Shiguang Shan, Yonggang Qi, and Xinlong Wang.
\newblock Autoregressive video generation without vector quantization.
\newblock In \emph{International Conference on Learning Representations}, 2025.

\bibitem[Dhouib et~al.(2025)Dhouib, Buscaldi, Vanier, and
  Shabou]{dhouib2025pact}
Mohamed Dhouib, Davide Buscaldi, Sonia Vanier, and Aymen Shabou.
\newblock {PACT}: Pruning and clustering-based token reduction for faster
  visual language models.
\newblock In \emph{Proceedings of the IEEE/CVF Conference on Computer Vision
  and Pattern Recognition}, pages 14582--14592, 2025.

\bibitem[Di et~al.(2025)Di, Yu, Zhang, Li, Zhong, Cheng, Li, He, Shu, and
  Jiang]{di2025rekv}
Shangzhe Di, Zhelun Yu, Guanghao Zhang, Haoyuan Li, Tao Zhong, Hao Cheng, Bolin
  Li, Wanggui He, Fangxun Shu, and Hao Jiang.
\newblock Streaming video question-answering with in-context video {KV}-cache
  retrieval.
\newblock In \emph{International Conference on Learning Representations}, 2025.

\bibitem[Dou et~al.(2026)Dou, Li, Cui, Zhou, Wang, and Zhu]{dou2026slotmemory}
Weijia Dou, Hui Li, Jiahao Cui, Lei Zhou, Jingdong Wang, and Siyu Zhu.
\newblock {SlotMemory}: Object-centric {KV} memory for streaming long-video
  generation.
\newblock \emph{arXiv preprint arXiv:2605.31033}, 2026.

\bibitem[Elmoghany et~al.(2026)Elmoghany, Zhao, Shen, Mukherjee, Zhou, Wu, Lai,
  Yoon, Rossi, Rashwan, et~al.]{elmoghany2026infinitystory}
Mohamed Elmoghany, Liangbing Zhao, Xiaoqian Shen, Subhojyoti Mukherjee, Yang
  Zhou, Gang Wu, Viet~Dac Lai, Seunghyun Yoon, Ryan Rossi, Abdullah Rashwan,
  et~al.
\newblock {InfinityStory}: Unlimited video generation with world consistency
  and character-aware shot transitions.
\newblock \emph{arXiv preprint arXiv:2603.03646}, 2026.

\bibitem[Gong et~al.(2014)Gong, Chao, Grauman, and Sha]{gong2014diverse}
Boqing Gong, Wei-Lun Chao, Kristen Grauman, and Fei Sha.
\newblock Diverse sequential subset selection for supervised video
  summarization.
\newblock In \emph{Advances in Neural Information Processing Systems}, 2014.

\bibitem[Gonzalez(1985)]{gonzalez1985clustering}
Teofilo~F. Gonzalez.
\newblock Clustering to minimize the maximum intercluster distance.
\newblock \emph{Theoretical Computer Science}, 38:\penalty0 293--306, 1985.

\bibitem[Gu et~al.(2025)Gu, Mao, and Shou]{gu2025far}
Yuchao Gu, Weijia Mao, and Mike~Zheng Shou.
\newblock Long-context autoregressive video modeling with next-frame
  prediction.
\newblock \emph{arXiv preprint arXiv:2503.19325}, 2025.

\bibitem[Guo et~al.(2026{\natexlab{a}})Guo, Jia, Li, Li, Cai, Wang, Li, and
  Lu]{guo2026dummyforcing}
Hang Guo, Zhaoyang Jia, Jiahao Li, Bin Li, Yuanhao Cai, Jiangshan Wang, Yawei
  Li, and Yan Lu.
\newblock Efficient autoregressive video diffusion with dummy head.
\newblock \emph{arXiv preprint arXiv:2601.20499}, 2026{\natexlab{a}}.

\bibitem[Guo et~al.(2026{\natexlab{b}})Guo, Wei, Li, Huang, Liu, Luo, Wei, Zhu,
  Wang, Xu, Wang, Wan, Fan, and Hou]{guo2026contextmaster}
Xu Guo, Zhengxuan Wei, Xinghui Li, Hanzhuo Huang, Xinyu Liu, Xiangyang Luo, Min
  Wei, Yiran Zhu, Qiulin Wang, Yulong Xu, Xintao Wang, Pengfei Wan, Qi Fan, and
  Xiangwang Hou.
\newblock {ContextMaster}: Interactive multi-shot video creation via
  fixed-budget sparse context routing.
\newblock \emph{arXiv preprint arXiv:2608.04956}, 2026{\natexlab{b}}.

\bibitem[Guo et~al.(2025)Guo, Yang, Yang, Ma, Lin, Yang, Lin, and
  Jiang]{guo2025lct}
Yuwei Guo, Ceyuan Yang, Ziyan Yang, Zhibei Ma, Zhijie Lin, Zhenheng Yang, Dahua
  Lin, and Lu Jiang.
\newblock Long context tuning for video generation.
\newblock In \emph{Proceedings of the IEEE/CVF International Conference on
  Computer Vision}, 2025.

\bibitem[He et~al.(2024)He, Li, Jang, Jia, Cao, Shah, Shrivastava, and
  Lim]{he2024malmm}
Bo He, Hengduo Li, Young~Kyun Jang, Menglin Jia, Xuefei Cao, Ashish Shah,
  Abhinav Shrivastava, and Ser-Nam Lim.
\newblock {MA-LMM}: Memory-augmented large multimodal model for long-term video
  understanding.
\newblock In \emph{Proceedings of the IEEE/CVF Conference on Computer Vision
  and Pattern Recognition}, 2024.

\bibitem[He et~al.(2025)He, Liu, Li, Huang, Qiao, Ouyang, and
  Liu]{he2025cut2next}
Jingwen He, Hongbo Liu, Jiajun Li, Ziqi Huang, Yu Qiao, Wanli Ouyang, and Ziwei
  Liu.
\newblock {Cut2Next}: Generating next shot via in-context tuning.
\newblock \emph{arXiv preprint arXiv:2508.08244}, 2025.

\bibitem[He et~al.(2026)He, Wei, Yang, and Ordonez]{he2026entitybench}
Ruozhen He, Meng Wei, Ziyan Yang, and Vicente Ordonez.
\newblock {EntityBench}: Towards entity-consistent long-range multi-shot video
  generation.
\newblock \emph{arXiv preprint arXiv:2605.15199}, 2026.

\bibitem[Henschel et~al.(2024)Henschel, Khachatryan, Poghosyan, Hayrapetyan,
  Tadevosyan, Wang, Navasardyan, and Shi]{henschel2024streamingt2v}
Roberto Henschel, Levon Khachatryan, Hayk Poghosyan, Daniil Hayrapetyan, Vahram
  Tadevosyan, Zhangyang Wang, Shant Navasardyan, and Humphrey Shi.
\newblock {StreamingT2V}: Consistent, dynamic, and extendable long video
  generation from text.
\newblock \emph{arXiv preprint arXiv:2403.14773}, 2024.

\bibitem[Hu et~al.(2026)Hu, Yang, Huang, Han, and Chen]{hu2026longliverag}
Qixin Hu, Shuai Yang, Wei Huang, Song Han, and Yukang Chen.
\newblock {LongLive-RAG}: A general retrieval-augmented framework for long
  video generation.
\newblock \emph{arXiv preprint arXiv:2606.02553}, 2026.

\bibitem[Huang et~al.(2025)Huang, Li, He, Zhou, and
  Shechtman]{huang2025selfforcing}
Xun Huang, Zhengqi Li, Guande He, Mingyuan Zhou, and Eli Shechtman.
\newblock Self forcing: Bridging the train-test gap in autoregressive video
  diffusion.
\newblock In \emph{Advances in Neural Information Processing Systems}, 2025.

\bibitem[Huang et~al.(2026)Huang, Chen, Dai, Zheng, Huang, Zhang, Zou, Xiong,
  and Li]{huang2026cineweaver}
Yuyang Huang, Yabo Chen, Wenrui Dai, Ziyang Zheng, Haibin Huang, Chi Zhang,
  Junni Zou, Hongkai Xiong, and Xuelong Li.
\newblock {CineWeaver}: Training-free reference-controllable multi-shot long
  video generation for cinematic storytelling.
\newblock \emph{arXiv preprint arXiv:2607.26529}, 2026.

\bibitem[Huang et~al.(2024)Huang, He, Yu, Zhang, Si, Jiang, Zhang, Wu, Jin,
  Chanpaisit, Wang, Chen, Wang, Lin, Qiao, and Liu]{huang2024vbench}
Ziqi Huang, Yinan He, Jiashuo Yu, Fan Zhang, Chenyang Si, Yuming Jiang, Yuanhan
  Zhang, Tianxing Wu, Qingyang Jin, Nattapol Chanpaisit, Yaohui Wang, Xinyuan
  Chen, Limin Wang, Dahua Lin, Yu Qiao, and Ziwei Liu.
\newblock {VBench}: Comprehensive benchmark suite for video generative models.
\newblock In \emph{Proceedings of the IEEE/CVF Conference on Computer Vision
  and Pattern Recognition}, 2024.

\bibitem[Ji et~al.(2025)Ji, Chen, Yang, Tao, Wan, and Zhao]{ji2025memflow}
Sihui Ji, Xi Chen, Shuai Yang, Xin Tao, Pengfei Wan, and Hengshuang Zhao.
\newblock {MemFlow}: Flowing adaptive memory for consistent and efficient long
  video narratives.
\newblock \emph{arXiv preprint arXiv:2512.14699}, 2025.

\bibitem[Ji et~al.(2026)Ji, Zhong, Zhang, Yang, Jin, Qin, Luo, Mao, Liu, and
  Li]{ji2026forcingkv}
Yicheng Ji, Zhizhou Zhong, Jun Zhang, Qin Yang, XiTai Jin, Ying Qin, Wenhan
  Luo, Shuiyang Mao, Wei Liu, and Huan Li.
\newblock Forcing-{KV}: Hybrid {KV} cache compression for efficient
  autoregressive video diffusion models.
\newblock \emph{arXiv preprint arXiv:2605.09681}, 2026.

\bibitem[Jia et~al.(2025)Jia, Lu, Huang, Wang, Huang, Chen, Liu, Jiang, and
  Mao]{jia2025moga}
Weinan Jia, Yuning Lu, Mengqi Huang, Hualiang Wang, Binyuan Huang, Nan Chen, Mu
  Liu, Jidong Jiang, and Zhendong Mao.
\newblock {MoGA}: Mixture-of-groups attention for end-to-end long video
  generation.
\newblock \emph{arXiv preprint arXiv:2510.18692}, 2025.

\bibitem[Jin et~al.(2025)Jin, Sun, Li, Xu, Xu, Jiang, Zhuang, Huang, Song, Mu,
  and Lin]{jin2025pyramidal}
Yang Jin, Zhicheng Sun, Ningyuan Li, Kun Xu, Kun Xu, Hao Jiang, Nan Zhuang,
  Quzhe Huang, Yang Song, Yadong Mu, and Zhouchen Lin.
\newblock Pyramidal flow matching for efficient video generative modeling.
\newblock In \emph{International Conference on Learning Representations}, 2025.

\bibitem[Joo et~al.(2026)Joo, Park, Lee, Lee, and Kim]{joo2026covrag}
Minseok Joo, Dogyun Park, Taehoon Lee, Kyujin Lee, and Hyunwoo~J. Kim.
\newblock Retrieve what's missing: Coverage-maximizing retrieval for consistent
  long video generation.
\newblock \emph{arXiv preprint arXiv:2606.02479}, 2026.

\bibitem[Kara et~al.(2025)Kara, Singh, Liu, Ceylan, Rehg, and
  Hinz]{kara2025shotadapter}
Ozgur Kara, Krishna~Kumar Singh, Feng Liu, Duygu Ceylan, James~M. Rehg, and
  Tobias Hinz.
\newblock {ShotAdapter}: Text-to-multi-shot video generation with diffusion
  models.
\newblock In \emph{Proceedings of the IEEE/CVF Conference on Computer Vision
  and Pattern Recognition}, 2025.

\bibitem[Ke et~al.(2021)Ke, Wang, Wang, Milanfar, and Yang]{ke2021musiq}
Junjie Ke, Qifei Wang, Yilin Wang, Peyman Milanfar, and Feng Yang.
\newblock {MUSIQ}: Multi-scale image quality transformer.
\newblock In \emph{Proceedings of the IEEE/CVF International Conference on
  Computer Vision (ICCV)}, pages 5148--5157, 2021.

\bibitem[Kim et~al.(2024)Kim, Kang, Choi, and Han]{kim2024fifo}
Jihwan Kim, Junoh Kang, Jinyoung Choi, and Bohyung Han.
\newblock {FIFO-Diffusion}: Generating infinite videos from text without
  training.
\newblock In \emph{Advances in Neural Information Processing Systems}, 2024.

\bibitem[Kim et~al.(2025)Kim, Oh, Wang, Lee, and Shin]{kim2025syncos}
Subin Kim, Seoung~Wug Oh, Jui-Hsien Wang, Joon-Young Lee, and Jinwoo Shin.
\newblock Tuning-free multi-event long video generation via synchronized
  coupled sampling.
\newblock \emph{arXiv preprint arXiv:2503.08605}, 2025.

\bibitem[Kim et~al.(2026)Kim, Hu, Kuo, and Beerel]{kim2026memrope}
Youngrae Kim, Qixin Hu, C.-C.~Jay Kuo, and Peter~A. Beerel.
\newblock {MemRoPE}: Training-free infinite video generation via evolving
  memory tokens.
\newblock In \emph{European Conference on Computer Vision}, 2026.

\bibitem[Kong et~al.(2024)Kong, Tian, Zhang, Min, Dai, Zhou, Xiong, Li, Wu,
  Zhang, et~al.]{kong2024hunyuanvideo}
Weijie Kong, Qi Tian, Zijian Zhang, Rox Min, Zuozhuo Dai, Jin Zhou, Jiangfeng
  Xiong, Xin Li, Bo Wu, Jianwei Zhang, et~al.
\newblock {HunyuanVideo}: A systematic framework for large video generative
  models.
\newblock \emph{arXiv preprint arXiv:2412.03603}, 2024.

\bibitem[Kulesza and Taskar(2012)]{kulesza2012dpp}
Alex Kulesza and Ben Taskar.
\newblock Determinantal point processes for machine learning.
\newblock \emph{Foundations and Trends in Machine Learning}, 5\penalty0
  (2--3):\penalty0 123--286, 2012.

\bibitem[Lai et~al.(2026)Lai, Shao, Dou, Zhu, and Wang]{lai2026groundshot}
Yixuan Lai, Tianjia Shao, Weijia Dou, Siyu Zhu, and Jingdong Wang.
\newblock {GroundShot}: Visually consistent multi-shot long video generation
  via entity-grounded shot scheduling.
\newblock \emph{arXiv preprint arXiv:2606.20799}, 2026.

\bibitem[Li et~al.(2026)Li, Zhang, Zhou, Zuo, Wang, Zhou, Sang, and
  Gao]{li2026tethermem}
Chen Li, Peng Zhang, Hanyu Zhou, Jialong Zuo, Fei Wang, Daiguo Zhou, Nong Sang,
  and Changxin Gao.
\newblock Tether the subject, release the scene: Query-aware memory routing for
  long-horizon autoregressive video generation.
\newblock \emph{arXiv preprint arXiv:2608.26902}, 2026.

\bibitem[Li et~al.(2025{\natexlab{a}})Li, Torr, Vedaldi, and Jakab]{li2025vmem}
Runjia Li, Philip Torr, Andrea Vedaldi, and Tomas Jakab.
\newblock {VMem}: Consistent interactive video scene generation with
  surfel-indexed view memory.
\newblock \emph{arXiv preprint arXiv:2506.18903}, 2025{\natexlab{a}}.

\bibitem[Li et~al.(2025{\natexlab{b}})Li, Pan, Luan, Gao, and
  Alahi]{li2025stablevideoinfinity}
Wuyang Li, Wentao Pan, Po-Chien Luan, Yang Gao, and Alexandre Alahi.
\newblock Stable video infinity: Infinite-length video generation with error
  recycling.
\newblock \emph{arXiv preprint arXiv:2510.09212}, 2025{\natexlab{b}}.

\bibitem[Li et~al.(2024)Li, Huang, Yang, Venkitesh, Locatelli, Ye, Cai, Lewis,
  and Chen]{li2024snapkv}
Yuhong Li, Yingbing Huang, Bowen Yang, Bharat Venkitesh, Acyr Locatelli,
  Hanchen Ye, Tianle Cai, Patrick Lewis, and Deming Chen.
\newblock {SnapKV}: {LLM} knows what you are looking for before generation.
\newblock In \emph{Advances in Neural Information Processing Systems}, 2024.

\bibitem[Lian et~al.(2024)Lian, Shi, Yala, Darrell, and Li]{lian2024lvd}
Long Lian, Baifeng Shi, Adam Yala, Trevor Darrell, and Boyi Li.
\newblock {LLM}-grounded video diffusion models.
\newblock In \emph{International Conference on Learning Representations}, 2024.

\bibitem[Lin et~al.(2024)Lin, Zala, Cho, and Bansal]{lin2024videodirectorgpt}
Han Lin, Abhay Zala, Jaemin Cho, and Mohit Bansal.
\newblock {VideoDirectorGPT}: Consistent multi-scene video generation via
  {LLM}-guided planning.
\newblock In \emph{Conference on Language Modeling}, 2024.

\bibitem[Liu et~al.(2026{\natexlab{a}})Liu, Xing, Mao, Li, Zhang, He, Wang,
  Wang, Liu, Haffari, and Zhuang]{liu2026reca}
Akide Liu, Jinbo Xing, Chaojie Mao, Ye Li, Zeyu Zhang, Yefei He, Weijie Wang,
  Zihan Wang, Yu Liu, Gholamreza Haffari, and Bohan Zhuang.
\newblock {ReCA}: Multi-shot long video extrapolation via recursive context
  allocation.
\newblock \emph{arXiv preprint arXiv:2605.26525}, 2026{\natexlab{a}}.

\bibitem[Liu et~al.(2026{\natexlab{b}})Liu, Zhang, Jiang, Wang, Liang, Xue, Yi,
  and Liu]{liu2026iamflow}
Jinzhuo Liu, Jiangning Zhang, Wencan Jiang, Yabiao Wang, Dingkang Liang, Zhucun
  Xue, Ran Yi, and Yong Liu.
\newblock Advancing narrative long video generation via training-free
  identity-aware memory.
\newblock \emph{arXiv preprint arXiv:2605.18733}, 2026{\natexlab{b}}.

\bibitem[Liu et~al.(2025)Liu, Hu, Xu, Shan, and Lu]{liu2025rollingforcing}
Kunhao Liu, Wenbo Hu, Jiale Xu, Ying Shan, and Shijian Lu.
\newblock Rolling forcing: Autoregressive long video diffusion in real time.
\newblock \emph{arXiv preprint arXiv:2509.25161}, 2025.

\bibitem[Liu et~al.(2026{\natexlab{c}})Liu, Zhang, Zhang, and
  Du]{liu2026slotmem}
Yilai Liu, Xin Zhang, Shiyuan Zhang, and Hongyang Du.
\newblock {SlotMem}: Character-addressable internal memory for narrative long
  video generation.
\newblock \emph{arXiv preprint arXiv:2607.15772}, 2026{\natexlab{c}}.

\bibitem[Liu et~al.(2023)Liu, Desai, Liao, Wang, Xie, Xu, Kyrillidis, and
  Shrivastava]{liu2023scissorhands}
Zichang Liu, Aditya Desai, Fangshuo Liao, Weitao Wang, Victor Xie, Zhaozhuo Xu,
  Anastasios Kyrillidis, and Anshumali Shrivastava.
\newblock Scissorhands: Exploiting the persistence of importance hypothesis for
  {LLM} {KV} cache compression at test time.
\newblock In \emph{Advances in Neural Information Processing Systems}, 2023.

\bibitem[Long et~al.(2024)Long, Qiu, Yao, and Mei]{long2024videostudio}
Fuchen Long, Zhaofan Qiu, Ting Yao, and Tao Mei.
\newblock {VideoStudio}: Generating consistent-content and multi-scene videos.
\newblock In \emph{European Conference on Computer Vision}, 2024.

\bibitem[Lu et~al.(2026)Lu, Zeng, Li, Ouyang, Wang, Cheng, Zhu, Cao, Zhang,
  Zhu, Shen, and Zhang]{lu2026rewardforcing}
Yunhong Lu, Yanhong Zeng, Haobo Li, Hao Ouyang, Qiuyu Wang, Ka~Leong Cheng,
  Jiapeng Zhu, Hengyuan Cao, Zhipeng Zhang, Xing Zhu, Yujun Shen, and Min
  Zhang.
\newblock Reward forcing: Efficient streaming video generation with rewarded
  distribution matching distillation.
\newblock In \emph{Proceedings of the IEEE/CVF Conference on Computer Vision
  and Pattern Recognition}, 2026.

\bibitem[Luo et~al.(2026{\natexlab{a}})Luo, Liu, Wang, Liu, Chen, Wang, Zhu,
  Gao, Hu, Sun, and Chen]{luo2026futureforcing}
Jiayi Luo, Qiyan Liu, Tengyang Wang, JunHao Liu, Jiayu Chen, Cong Wang, Hanxin
  Zhu, Chen Gao, Xiaobin Hu, Qingyun Sun, and Zhibo Chen.
\newblock Future forcing: Future-aware training-free {KV} cache policy for
  autoregressive video generation.
\newblock \emph{arXiv preprint arXiv:2605.30083}, 2026{\natexlab{a}}.

\bibitem[Luo et~al.(2026{\natexlab{b}})Luo, Shi, Zhuang, Chen, Liu, Wang, Wan,
  and Xue]{luo2026shotstream}
Yawen Luo, Xiaoyu Shi, Junhao Zhuang, Yutian Chen, Quande Liu, Xintao Wang,
  Pengfei Wan, and Tianfan Xue.
\newblock {ShotStream}: Streaming multi-shot video generation for interactive
  storytelling.
\newblock In \emph{European Conference on Computer Vision}, 2026{\natexlab{b}}.

\bibitem[Meng et~al.(2026{\natexlab{a}})Meng, Liu, Ouyang, Wang, Cheng, Yu,
  Wang, Li, Zhu, Zeng, Zhu, Shen, Chen, and Qu]{meng2026causalcine}
Yihao Meng, Zichen Liu, Hao Ouyang, Qiuyu Wang, Ka~Leong Cheng, Yue Yu, Hanlin
  Wang, Haobo Li, Jiapeng Zhu, Yanhong Zeng, Xing Zhu, Yujun Shen, Qifeng Chen,
  and Huamin Qu.
\newblock {CausalCine}: Real-time autoregressive generation for multi-shot
  video narratives.
\newblock \emph{arXiv preprint arXiv:2605.12496}, 2026{\natexlab{a}}.

\bibitem[Meng et~al.(2026{\natexlab{b}})Meng, Ouyang, Yu, Wang, Wang, Cheng,
  Wang, Ma, Li, Chen, Zeng, Zhu, Shen, and Qu]{meng2026holocine}
Yihao Meng, Hao Ouyang, Yue Yu, Qiuyu Wang, Wen Wang, Ka~Leong Cheng, Hanlin
  Wang, Shuailei Ma, Yixuan Li, Cheng Chen, Yanhong Zeng, Xing Zhu, Yujun Shen,
  and Huamin Qu.
\newblock {HoloCine}: Holistic generation of cinematic multi-shot long video
  narratives.
\newblock In \emph{Proceedings of the IEEE/CVF Conference on Computer Vision
  and Pattern Recognition}, 2026{\natexlab{b}}.

\bibitem[{Microsoft}(2024)]{microsoft2024phi35mini}
{Microsoft}.
\newblock {Phi-3.5-mini-instruct} model card.
\newblock \url{https://huggingface.co/microsoft/Phi-3.5-mini-instruct}, 2024.

\bibitem[{Mistral AI}(2024)]{mistralai2024mistral03}
{Mistral AI}.
\newblock {Mistral-7B-Instruct-v0.3} model card.
\newblock \url{https://huggingface.co/mistralai/Mistral-7B-Instruct-v0.3},
  2024.

\bibitem[Oh et~al.(2024)Oh, Jeong, Kim, Byeon, Kim, Kim, and Kim]{oh2024mevg}
Gyeongrok Oh, Jaehwan Jeong, Sieun Kim, Wonmin Byeon, Jinkyu Kim, Sungwoong
  Kim, and Sangpil Kim.
\newblock {MEVG}: Multi-event video generation with text-to-video models.
\newblock In \emph{European Conference on Computer Vision}, 2024.

\bibitem[Oquab et~al.(2024)Oquab, Darcet, Moutakanni, Vo, Szafraniec, Khalidov,
  Fernandez, Haziza, Massa, El-Nouby, Assran, Ballas, Galuba, Howes, Huang, Li,
  Misra, Rabbat, Sharma, Synnaeve, Xu, Jegou, Mairal, Labatut, Joulin, and
  Bojanowski]{oquab2024dinov2}
Maxime Oquab, Timoth{\'e}e Darcet, Th{\'e}o Moutakanni, Huy~V. Vo, Marc
  Szafraniec, Vasil Khalidov, Pierre Fernandez, Daniel Haziza, Francisco Massa,
  Alaaeldin El-Nouby, Mido Assran, Nicolas Ballas, Wojciech Galuba, Russell
  Howes, Po-Yao Huang, Shang-Wen Li, Ishan Misra, Michael Rabbat, Vasu Sharma,
  Gabriel Synnaeve, Hu Xu, Herv{\'e} Jegou, Julien Mairal, Patrick Labatut,
  Armand Joulin, and Piotr Bojanowski.
\newblock {DINOv2}: Learning robust visual features without supervision.
\newblock \emph{Transactions on Machine Learning Research}, 2024.

\bibitem[Oren et~al.(2024)Oren, Hassid, Yarden, Adi, and
  Schwartz]{oren2024tova}
Matanel Oren, Michael Hassid, Nir Yarden, Yossi Adi, and Roy Schwartz.
\newblock Transformers are multi-state {RNNs}.
\newblock \emph{arXiv preprint arXiv:2401.06104}, 2024.

\bibitem[Qi et~al.(2025)Qi, Yuan, Feng, Fang, Liu, Zhou, He, Xie, and
  Zhang]{qi2025mask2dit}
Tianhao Qi, Jianlong Yuan, Wanquan Feng, Shancheng Fang, Jiawei Liu, SiYu Zhou,
  Qian He, Hongtao Xie, and Yongdong Zhang.
\newblock {Mask$^2$DiT}: Dual mask-based diffusion transformer for multi-scene
  long video generation.
\newblock In \emph{Proceedings of the IEEE/CVF Conference on Computer Vision
  and Pattern Recognition}, 2025.

\bibitem[Qiu et~al.(2024)Qiu, Xia, Zhang, He, Wang, Shan, and
  Liu]{qiu2024freenoise}
Haonan Qiu, Menghan Xia, Yong Zhang, Yingqing He, Xintao Wang, Ying Shan, and
  Ziwei Liu.
\newblock {FreeNoise}: Tuning-free longer video diffusion via noise
  rescheduling.
\newblock In \emph{International Conference on Learning Representations}, 2024.

\bibitem[Radford et~al.(2021)Radford, Kim, Hallacy, Ramesh, Goh, Agarwal,
  Sastry, Askell, Mishkin, Clark, Krueger, and Sutskever]{radford2021clip}
Alec Radford, Jong~Wook Kim, Chris Hallacy, Aditya Ramesh, Gabriel Goh,
  Sandhini Agarwal, Girish Sastry, Amanda Askell, Pamela Mishkin, Jack Clark,
  Gretchen Krueger, and Ilya Sutskever.
\newblock Learning transferable visual models from natural language
  supervision.
\newblock In \emph{International Conference on Machine Learning}, 2021.

\bibitem[{Sand.ai} et~al.(2025){Sand.ai}, Teng, Jia, Sun, Li, Li, Tang, Han,
  Zhang, Zhang, Luo, et~al.]{sandai2025magi1}
{Sand.ai}, Hansi Teng, Hongyu Jia, Lei Sun, Lingzhi Li, Maolin Li, Mingqiu
  Tang, Shuai Han, Tianning Zhang, W.~Q. Zhang, Weifeng Luo, et~al.
\newblock {MAGI-1}: Autoregressive video generation at scale.
\newblock \emph{arXiv preprint arXiv:2505.13211}, 2025.

\bibitem[Sener and Savarese(2018)]{sener2018coreset}
Ozan Sener and Silvio Savarese.
\newblock Active learning for convolutional neural networks: A core-set
  approach.
\newblock In \emph{International Conference on Learning Representations}, 2018.

\bibitem[Shen et~al.(2024)Shen, Xiong, Zhao, Wu, Chen, Zhu, Liu, Xiao,
  Varadarajan, Bordes, Liu, Xu, Kim, Soran, Krishnamoorthi, Elhoseiny, and
  Chandra]{shen2024longvu}
Xiaoqian Shen, Yunyang Xiong, Changsheng Zhao, Lemeng Wu, Jun Chen, Chenchen
  Zhu, Zechun Liu, Fanyi Xiao, Balakrishnan Varadarajan, Florian Bordes, Zhuang
  Liu, Hu Xu, Hyunwoo~J. Kim, Bilge Soran, Raghuraman Krishnamoorthi, Mohamed
  Elhoseiny, and Vikas Chandra.
\newblock {LongVU}: Spatiotemporal adaptive compression for long video-language
  understanding.
\newblock \emph{arXiv preprint arXiv:2410.17434}, 2024.

\bibitem[Shi et~al.(2026{\natexlab{a}})Shi, Li, Deng, Xu, Chen, Wang, Hu, and
  Zhang]{li2026msvbench}
Haoyuan Shi, Yunxin Li, Nanhao Deng, Zhenran Xu, Xinyu Chen, Longyue Wang,
  Baotian Hu, and Min Zhang.
\newblock {MSVBench}: Towards human-level evaluation of multi-shot video
  generation.
\newblock In \emph{Findings of the Association for Computational Linguistics:
  ACL 2026}, pages 24034--24058, 2026{\natexlab{a}}.

\bibitem[Shi et~al.(2026{\natexlab{b}})Shi, Li, Niu, Li, Zheng, Zhang, and
  Zheng]{shi2026surpriseforcing}
Shuwei Shi, Zhen Li, Muyao Niu, Chuanhao Li, Bo Zheng, Kaipeng Zhang, and
  Yinqiang Zheng.
\newblock Surprise forcing: What to remember, when to skip in long video
  generation.
\newblock \emph{arXiv preprint arXiv:2607.18436}, 2026{\natexlab{b}}.

\bibitem[Shin et~al.(2026)Shin, Choi, Jo, Kim, Choi, Lee, Choi, and
  Choi]{shin2026idforcing}
Jeongwoo Shin, Youngyoon Choi, Sangwoo Jo, Hyunmog Kim, Sungjoon Choi, Joonseok
  Lee, Jaewoong Choi, and Jaemoo Choi.
\newblock In-distribution forcing for long video generation at test time.
\newblock \emph{arXiv preprint arXiv:2610.03120}, 2026.

\bibitem[Sun et~al.(2025)Sun, Lu, Wang, Chen, Xu, Luo, Zhang, and
  Li]{sun2025mdp3}
Hui Sun, Shiyin Lu, Huanyu Wang, Qing-Guo Chen, Zhao Xu, Weihua Luo, Kaifu
  Zhang, and Ming Li.
\newblock {MDP3}: A training-free approach for list-wise frame selection in
  video-{LLMs}.
\newblock \emph{arXiv preprint arXiv:2501.02885}, 2025.

\bibitem[Tan et~al.(2026)Tan, Li, Zhang, Jia, Yang, Zhang, and
  Zhang]{tan2026swift}
Shanwen Tan, Hao Li, Jingtao Zhang, Xiaosong Jia, Xue Yang, Shaofeng Zhang, and
  Yanyong Zhang.
\newblock {SWIFT}: Prompt-adaptive memory for efficient interactive long video
  generation.
\newblock \emph{arXiv preprint arXiv:2605.09442}, 2026.

\bibitem[Tang et~al.(2024)Tang, Zhao, Zhu, Xiao, Kasikci, and
  Han]{tang2024quest}
Jiaming Tang, Yilong Zhao, Kan Zhu, Guangxuan Xiao, Baris Kasikci, and Song
  Han.
\newblock Quest: Query-aware sparsity for efficient long-context {LLM}
  inference.
\newblock In \emph{International Conference on Machine Learning}, 2024.

\bibitem[{Team Wan} et~al.(2025){Team Wan}, Wang, Ai, Wen, Mao, Xie, Chen, Yu,
  Zhao, Yang, et~al.]{wan2025wan}
{Team Wan}, Ang Wang, Baole Ai, Bin Wen, Chaojie Mao, Chen-Wei Xie, Di Chen,
  Feiwu Yu, Haiming Zhao, Jianxiao Yang, et~al.
\newblock Wan: Open and advanced large-scale video generative models.
\newblock \emph{arXiv preprint arXiv:2503.20314}, 2025.

\bibitem[Vandersanden et~al.(2026)Vandersanden, Gadelha, Huang, Jeong, and
  Gryaditskaya]{vandersanden2026emvid}
Jente Vandersanden, Matheus Gadelha, Chun-Hao~P. Huang, Hyeonho Jeong, and
  Yulia Gryaditskaya.
\newblock {EM-Vid}: Training-free entity-centric memory for efficient and
  consistent multi-shot video generation.
\newblock \emph{arXiv preprint arXiv:2605.23610}, 2026.

\bibitem[Villegas et~al.(2023)Villegas, Babaeizadeh, Kindermans, Moraldo,
  Zhang, Saffar, Castro, Kunze, and Erhan]{villegas2023phenaki}
Ruben Villegas, Mohammad Babaeizadeh, Pieter-Jan Kindermans, Hernan Moraldo,
  Han Zhang, Mohammad~Taghi Saffar, Santiago Castro, Julius Kunze, and Dumitru
  Erhan.
\newblock Phenaki: Variable length video generation from open domain textual
  descriptions.
\newblock In \emph{International Conference on Learning Representations}, 2023.

\bibitem[Wan et~al.(2024)Wan, Wu, Zhang, Xin, Tao, Zhu, Wang, Luo, Xiong, Wang,
  and Zhang]{wan2024d2o}
Zhongwei Wan, Xinjian Wu, Yu Zhang, Yi Xin, Chaofan Tao, Zhihong Zhu, Xin Wang,
  Siqi Luo, Jing Xiong, Longyue Wang, and Mi Zhang.
\newblock {D2O}: Dynamic discriminative operations for efficient long-context
  inference of large language models.
\newblock \emph{arXiv preprint arXiv:2406.13035}, 2024.

\bibitem[Wang et~al.(2023)Wang, Chen, Song, Ye, Liu, and Li]{wang2023genlvideo}
Fu-Yun Wang, Wenshuo Chen, Guanglu Song, Han-Jia Ye, Yu Liu, and Hongsheng Li.
\newblock {Gen-L-Video}: Multi-text to long video generation via temporal
  co-denoising.
\newblock \emph{arXiv preprint arXiv:2305.18264}, 2023.

\bibitem[Wang et~al.(2025)Wang, Sheng, Cai, Zhang, Yan, Feng, Deng, and
  Ye]{wang2025echoshot}
Jiahao Wang, Hualian Sheng, Sijia Cai, Weizhan Zhang, Caixia Yan, Yachuang
  Feng, Bing Deng, and Jieping Ye.
\newblock {EchoShot}: Multi-shot portrait video generation.
\newblock \emph{arXiv preprint arXiv:2506.15838}, 2025.

\bibitem[Wang et~al.(2026{\natexlab{a}})Wang, Shi, Li, Bian, Liu, Lu, Wang,
  Wan, Gai, and Jia]{wang2026multishotmaster}
Qinghe Wang, Xiaoyu Shi, Baolu Li, Weikang Bian, Quande Liu, Huchuan Lu, Xintao
  Wang, Pengfei Wan, Kun Gai, and Xu Jia.
\newblock {MultiShotMaster}: A controllable multi-shot video generation
  framework.
\newblock In \emph{Proceedings of the IEEE/CVF Conference on Computer Vision
  and Pattern Recognition}, 2026{\natexlab{a}}.

\bibitem[Wang et~al.(2026{\natexlab{b}})Wang, Shi, Li, Zhou, Liu, Ma, and
  Wan]{wang2026subjectanchor}
Xinyu Wang, Huafeng Shi, Zian Li, Yan Zhou, Xiaoqiang Liu, Yue Ma, and Pengfei
  Wan.
\newblock {SubjectAnchor}: Subject-aware memory-to-video for multi-shot
  storytelling.
\newblock \emph{arXiv preprint arXiv:2609.34502}, 2026{\natexlab{b}}.

\bibitem[Wang et~al.(2024{\natexlab{a}})Wang, He, Li, Li, Yu, Ma, Li, Chen,
  Chen, Wang, Luo, Liu, Wang, Wang, and Qiao]{wang2024internvid}
Yi Wang, Yinan He, Yizhuo Li, Kunchang Li, Jiashuo Yu, Xin Ma, Xinhao Li, Guo
  Chen, Xinyuan Chen, Yaohui Wang, Ping Luo, Ziwei Liu, Yali Wang, Limin Wang,
  and Yu Qiao.
\newblock {InternVid}: A large-scale video-text dataset for multimodal
  understanding and generation.
\newblock In \emph{International Conference on Learning Representations},
  2024{\natexlab{a}}.

\bibitem[Wang et~al.(2004)Wang, Bovik, Sheikh, and Simoncelli]{wang2004ssim}
Zhou Wang, Alan~C. Bovik, Hamid~R. Sheikh, and Eero~P. Simoncelli.
\newblock Image quality assessment: From error visibility to structural
  similarity.
\newblock \emph{IEEE Transactions on Image Processing}, 13\penalty0
  (4):\penalty0 600--612, 2004.

\bibitem[Wang et~al.(2024{\natexlab{b}})Wang, Li, Lin, Yoon, and
  Bansal]{wang2024dreamrunner}
Zun Wang, Jialu Li, Han Lin, Jaehong Yoon, and Mohit Bansal.
\newblock {DreamRunner}: Fine-grained compositional story-to-video generation
  with retrieval-augmented motion adaptation.
\newblock \emph{arXiv preprint arXiv:2411.16657}, 2024{\natexlab{b}}.

\bibitem[Wang et~al.(2026{\natexlab{c}})Wang, Yao, Qiu, Shi, Wang, He, Hong,
  and Li]{wang2026weaveforcing}
Ziyi Wang, Junchi Yao, Heqian Qiu, Wenbo Shi, Chengjiu Wang, Jinyang He, Binkai
  Hong, and Hongliang Li.
\newblock Weave forcing: Compositional memory routing for interactive long
  video generation.
\newblock \emph{arXiv preprint arXiv:2610.03510}, 2026{\natexlab{c}}.

\bibitem[Wei et~al.(2026)Wei, Ji, Wang, Liu, Zhang, Wang, Sun, and
  Hong]{wei2026memento}
Xuan Wei, Longbin Ji, Guan Wang, Xiangrui Liu, Zhenyu Zhang, Shuohuan Wang, Yu
  Sun, and Qingqi Hong.
\newblock Memento: Reconstruct to remember for consistent long video
  generation.
\newblock \emph{arXiv preprint arXiv:2606.14667}, 2026.

\bibitem[Wu et~al.(2026{\natexlab{a}})Wu, Feng, Zhang, Qin, Li, Fan, Liu, An,
  Huang, Xu, and Yang]{wu2026echoforcing}
Mingqiang Wu, Weilun Feng, Zhefeng Zhang, Haotong Qin, Yuqi Li, Guoxin Fan,
  Xiaokun Liu, Zhulin An, Libo Huang, Yongjun Xu, and Chuanguang Yang.
\newblock Echo-forcing: A scene memory framework for interactive long video
  generation.
\newblock \emph{arXiv preprint arXiv:2605.16003}, 2026{\natexlab{a}}.

\bibitem[Wu et~al.(2025{\natexlab{a}})Wu, Zhu, and Shou]{wu2025movieagent}
Weijia Wu, Zeyu Zhu, and Mike~Zheng Shou.
\newblock Automated movie generation via multi-agent {CoT} planning.
\newblock \emph{arXiv preprint arXiv:2503.07314}, 2025{\natexlab{a}}.

\bibitem[Wu et~al.(2025{\natexlab{b}})Wu, Gao, Qiao, Wang, and
  Chen]{wu2025cinetrans}
Xiaoxue Wu, Bingjie Gao, Yu Qiao, Yaohui Wang, and Xinyuan Chen.
\newblock {CineTrans}: Learning to generate videos with cinematic transitions
  via masked diffusion models.
\newblock \emph{arXiv preprint arXiv:2508.11484}, 2025{\natexlab{b}}.

\bibitem[Wu et~al.(2025{\natexlab{c}})Wu, Zhang, Xu, Zhou, Lu, and
  He]{wu2025memorypack}
Xiaofei Wu, Guozhen Zhang, Zhiyong Xu, Yuan Zhou, Qinglin Lu, and Xuming He.
\newblock Pack and force your memory: Long-form and consistent video
  generation.
\newblock \emph{arXiv preprint arXiv:2510.01784}, 2025{\natexlab{c}}.

\bibitem[Wu et~al.(2026{\natexlab{b}})Wu, Gao, Yu, Qiao, and
  Chen]{wu2026cinemem}
Xiaoxue Wu, Xinyu Gao, Fang Yu, Yu Qiao, and Xinyuan Chen.
\newblock {CineMem}: Attention-aligned fine-grained memory retrieval for
  multi-shot long video generation.
\newblock \emph{arXiv preprint arXiv:2610.17926}, 2026{\natexlab{b}}.

\bibitem[Wu et~al.(2025{\natexlab{d}})Wu, Siarohin, Menapace, Skorokhodov,
  Fang, Chordia, Gilitschenski, and Tulyakov]{wu2025mint}
Ziyi Wu, Aliaksandr Siarohin, Willi Menapace, Ivan Skorokhodov, Yuwei Fang,
  Varnith Chordia, Igor Gilitschenski, and Sergey Tulyakov.
\newblock Mind the time: Temporally-controlled multi-event video generation.
\newblock In \emph{Proceedings of the IEEE/CVF Conference on Computer Vision
  and Pattern Recognition}, 2025{\natexlab{d}}.

\bibitem[Xi et~al.(2026)Xi, Yang, Zhao, Li, Cai, Li, Lin, Zhang, Zhang, Li,
  et~al.]{xi2026quantvideogen}
Haocheng Xi, Shuo Yang, Yilong Zhao, Muyang Li, Han Cai, Xingyang Li, Yujun
  Lin, Zhuoyang Zhang, Jintao Zhang, Xiuyu Li, et~al.
\newblock Quant {VideoGen}: Auto-regressive long video generation via 2-bit
  {KV}-cache quantization.
\newblock In \emph{International Conference on Machine Learning}, 2026.

\bibitem[Xiao et~al.(2024{\natexlab{a}})Xiao, Zhang, Han, Xiao, Lin, Zhang,
  Liu, and Sun]{xiao2024infllm}
Chaojun Xiao, Pengle Zhang, Xu Han, Guangxuan Xiao, Yankai Lin, Zhengyan Zhang,
  Zhiyuan Liu, and Maosong Sun.
\newblock {InfLLM}: Training-free long-context extrapolation for {LLMs} with an
  efficient context memory.
\newblock \emph{arXiv preprint arXiv:2402.04617}, 2024{\natexlab{a}}.

\bibitem[Xiao et~al.(2024{\natexlab{b}})Xiao, Tian, Chen, Han, and
  Lewis]{xiao2024streamingllm}
Guangxuan Xiao, Yuandong Tian, Beidi Chen, Song Han, and Mike Lewis.
\newblock Efficient streaming language models with attention sinks.
\newblock In \emph{International Conference on Learning Representations},
  2024{\natexlab{b}}.

\bibitem[Xiao et~al.(2025{\natexlab{a}})Xiao, Yang, Zhang, Cai, Zhao, Guo,
  Wetzstein, Agrawala, Yuille, and Jiang]{xiao2025captaincinema}
Junfei Xiao, Ceyuan Yang, Lvmin Zhang, Shengqu Cai, Yang Zhao, Yuwei Guo,
  Gordon Wetzstein, Maneesh Agrawala, Alan Yuille, and Lu Jiang.
\newblock Captain cinema: Towards short movie generation.
\newblock \emph{arXiv preprint arXiv:2507.18634}, 2025{\natexlab{a}}.

\bibitem[Xiao et~al.(2025{\natexlab{b}})Xiao, Lan, Zhou, Ouyang, Yang, Zeng,
  and Pan]{xiao2025worldmem}
Zeqi Xiao, Yushi Lan, Yifan Zhou, Wenqi Ouyang, Shuai Yang, Yanhong Zeng, and
  Xingang Pan.
\newblock {WorldMem}: Long-term consistent world simulation with memory.
\newblock In \emph{Advances in Neural Information Processing Systems},
  2025{\natexlab{b}}.

\bibitem[Yan et~al.(2025)Yan, Cai, Wang, Zhou, Huang, and Yang]{yan2025presto}
Xin Yan, Yuxuan Cai, Qiuyue Wang, Yuan Zhou, Wenhao Huang, and Huan Yang.
\newblock Long video diffusion generation with segmented cross-attention and
  content-rich video data curation.
\newblock In \emph{Proceedings of the IEEE/CVF Conference on Computer Vision
  and Pattern Recognition}, 2025.

\bibitem[Yang et~al.(2025{\natexlab{a}})Yang, Li, Yang, Zhang, Hui, Zheng, Yu,
  Gao, Huang, Lv, et~al.]{yang2025qwen3}
An Yang, Anfeng Li, Baosong Yang, Beichen Zhang, Binyuan Hui, Bo Zheng, Bowen
  Yu, Chang Gao, Chengen Huang, Chenxu Lv, et~al.
\newblock Qwen3 technical report.
\newblock \emph{arXiv preprint arXiv:2505.09388}, 2025{\natexlab{a}}.

\bibitem[Yang et~al.(2026{\natexlab{a}})Yang, Huang, Chu, Xiao, Zhao, Wang, Li,
  Xie, Chen, Lu, Han, and Chen]{yang2026longlive}
Shuai Yang, Wei Huang, Ruihang Chu, Yicheng Xiao, Yuyang Zhao, Xianbang Wang,
  Muyang Li, Enze Xie, Yingcong Chen, Yao Lu, Song Han, and Yukang Chen.
\newblock {LongLive}: Real-time interactive long video generation.
\newblock In \emph{International Conference on Learning Representations},
  2026{\natexlab{a}}.

\bibitem[Yang et~al.(2026{\natexlab{b}})Yang, Zhang, Huang, Chen, Wu, He, Cai,
  Li, and Jiang]{yang2026anchorforcing}
Yang Yang, Tianyi Zhang, Wei Huang, Jinwei Chen, Boxi Wu, Xiaofei He, Deng Cai,
  Bo Li, and Peng-Tao Jiang.
\newblock Anchor forcing: Anchor memory and tri-region {RoPE} for interactive
  streaming video diffusion.
\newblock \emph{arXiv preprint arXiv:2603.13405}, 2026{\natexlab{b}}.

\bibitem[Yang et~al.(2025{\natexlab{b}})Yang, Teng, Zheng, Ding, Huang, Xu,
  Yang, Hong, Zhang, Feng, et~al.]{yang2025cogvideox}
Zhuoyi Yang, Jiayan Teng, Wendi Zheng, Ming Ding, Shiyu Huang, Jiazheng Xu,
  Yuanming Yang, Wenyi Hong, Xiaohan Zhang, Guanyu Feng, et~al.
\newblock {CogVideoX}: Text-to-video diffusion models with an expert
  transformer.
\newblock In \emph{International Conference on Learning Representations},
  2025{\natexlab{b}}.

\bibitem[Yesiltepe et~al.(2026)Yesiltepe, Meral, Akan, Oktay, and
  Yanardag]{yesiltepe2026infinityrope}
Hidir Yesiltepe, Tuna Han~Salih Meral, Adil~Kaan Akan, Kaan Oktay, and Pinar
  Yanardag.
\newblock Infinity-{RoPE}: Action-controllable infinite video generation
  emerges from autoregressive self-rollout.
\newblock In \emph{Proceedings of the IEEE/CVF Conference on Computer Vision
  and Pattern Recognition}, 2026.

\bibitem[Yi et~al.(2026)Yi, Jang, Cho, Nam, Yoon, and Kim]{yi2026deepforcing}
Jung Yi, Wooseok Jang, Paul~Hyunbin Cho, Jisu Nam, Heeji Yoon, and Seungryong
  Kim.
\newblock Deep forcing: Training-free long video generation with deep sink and
  participative compression.
\newblock In \emph{International Conference on Machine Learning}, 2026.

\bibitem[Yin et~al.(2024{\natexlab{a}})Yin, Gharbi, Park, Zhang, Shechtman,
  Durand, and Freeman]{yin2024dmd2}
Tianwei Yin, Micha{\"e}l Gharbi, Taesung Park, Richard Zhang, Eli Shechtman,
  Fr{\'e}do Durand, and William~T. Freeman.
\newblock Improved distribution matching distillation for fast image synthesis.
\newblock In \emph{Advances in Neural Information Processing Systems},
  2024{\natexlab{a}}.

\bibitem[Yin et~al.(2024{\natexlab{b}})Yin, Gharbi, Zhang, Shechtman, Durand,
  Freeman, and Park]{yin2024dmd}
Tianwei Yin, Micha{\"e}l Gharbi, Richard Zhang, Eli Shechtman, Fr{\'e}do
  Durand, William~T. Freeman, and Taesung Park.
\newblock One-step diffusion with distribution matching distillation.
\newblock In \emph{Proceedings of the IEEE/CVF Conference on Computer Vision
  and Pattern Recognition}, 2024{\natexlab{b}}.

\bibitem[Yin et~al.(2025)Yin, Zhang, Zhang, Freeman, Durand, Shechtman, and
  Huang]{yin2025causvid}
Tianwei Yin, Qiang Zhang, Richard Zhang, William~T. Freeman, Fr{\'e}do Durand,
  Eli Shechtman, and Xun Huang.
\newblock From slow bidirectional to fast autoregressive video diffusion
  models.
\newblock In \emph{Proceedings of the IEEE/CVF Conference on Computer Vision
  and Pattern Recognition}, 2025.

\bibitem[Yu et~al.(2025)Yu, Bai, Qin, Liu, Wang, Wan, Zhang, and
  Liu]{yu2025contextasmemory}
Jiwen Yu, Jianhong Bai, Yiran Qin, Quande Liu, Xintao Wang, Pengfei Wan, Di
  Zhang, and Xihui Liu.
\newblock Context as memory: Scene-consistent interactive long video generation
  with memory retrieval.
\newblock \emph{arXiv preprint arXiv:2506.03141}, 2025.

\bibitem[Yuan et~al.(2026)Yuan, Yin, Li, Huang, Yang, and Yuan]{yuan2026helios}
Shenghai Yuan, Yuanyang Yin, Zongjian Li, Xinwei Huang, Xiao Yang, and Li Yuan.
\newblock Helios: Real real-time long video generation model.
\newblock \emph{arXiv preprint arXiv:2603.04379}, 2026.

\bibitem[Zhang et~al.(2026)Zhang, Yu, Wu, Wen, Yan, Ding, Qi, and
  Zhang]{zhang2026d2pruner}
Evelyn Zhang, Fufu Yu, Aoqi Wu, Zichen Wen, Ke Yan, Shouhong Ding, Biqing Qi,
  and Linfeng Zhang.
\newblock {D2Pruner}: Debiased importance and structural diversity for {MLLM}
  token pruning.
\newblock In \emph{Proceedings of the AAAI Conference on Artificial
  Intelligence}, 2026.

\bibitem[Zhang et~al.(2025{\natexlab{a}})Zhang, Jiang, Wang, Fang, Zhi, Yan,
  Kang, Lu, and Pan]{zhang2025storymem}
Kaiwen Zhang, Liming Jiang, Angtian Wang, Jacob~Zhiyuan Fang, Tiancheng Zhi,
  Qing Yan, Hao Kang, Xin Lu, and Xingang Pan.
\newblock {StoryMem}: Multi-shot long video storytelling with memory.
\newblock \emph{arXiv preprint arXiv:2512.19539}, 2025{\natexlab{a}}.

\bibitem[Zhang et~al.(2025{\natexlab{b}})Zhang, Cai, Li, Wetzstein, and
  Agrawala]{zhang2025framepack}
Lvmin Zhang, Shengqu Cai, Muyang Li, Gordon Wetzstein, and Maneesh Agrawala.
\newblock Frame context packing and drift prevention in next-frame-prediction
  video diffusion models.
\newblock In \emph{Advances in Neural Information Processing Systems},
  2025{\natexlab{b}}.

\bibitem[Zhang et~al.(2023)Zhang, Sheng, Zhou, Chen, Zheng, Cai, Song, Tian,
  R{\'e}, Barrett, Wang, and Chen]{zhang2023h2o}
Zhenyu Zhang, Ying Sheng, Tianyi Zhou, Tianlong Chen, Lianmin Zheng, Ruisi Cai,
  Zhao Song, Yuandong Tian, Christopher R{\'e}, Clark Barrett, Zhangyang Wang,
  and Beidi Chen.
\newblock {H$_2$O}: Heavy-hitter oracle for efficient generative inference of
  large language models.
\newblock In \emph{Advances in Neural Information Processing Systems}, 2023.

\bibitem[Zhao et~al.(2024)Zhao, Liu, Wang, Chen, Wang, Chen, Zhang, and
  Shen]{zhao2024moviedreamer}
Canyu Zhao, Mingyu Liu, Wen Wang, Weihua Chen, Fan Wang, Hao Chen, Bo Zhang,
  and Chunhua Shen.
\newblock {MovieDreamer}: Hierarchical generation for coherent long visual
  sequence.
\newblock \emph{arXiv preprint arXiv:2407.16655}, 2024.

\bibitem[Zhao et~al.(2026{\natexlab{a}})Zhao, Wu, Gong, Wang, and
  Zhao]{zhao2026omnimem}
Lin Zhao, Yushu Wu, Yifan Gong, Yanzhi Wang, and Pu Zhao.
\newblock {OmniMem}: Scalable and adaptive memory retrieval for long video
  generation.
\newblock \emph{arXiv preprint arXiv:2605.30519}, 2026{\natexlab{a}}.

\bibitem[Zhao et~al.(2026{\natexlab{b}})Zhao, Chi, Zhang, Ma, Li, Fang, Tang,
  Gao, and Wu]{zhao2026densitykv}
Wenqu Zhao, Xuemin Chi, Xin Zhang, Guoqing Ma, Baorun Li, Jianjie Fang, Peizhi
  Tang, Chen Gao, and Wei Wu.
\newblock {DensityKV}: Density-guided {KV} cache compression for long video
  generation.
\newblock \emph{arXiv preprint arXiv:2608.27922}, 2026{\natexlab{b}}.

\bibitem[Zheng et~al.(2024)Zheng, Xu, Huang, Ma, Liu, Shu, Pang, Tang, Chen,
  Yang, and Lim]{zheng2024vgot}
Mingzhe Zheng, Yongqi Xu, Haojian Huang, Xuran Ma, Yexin Liu, Wenjie Shu,
  Yatian Pang, Feilong Tang, Qifeng Chen, Harry Yang, and Ser-Nam Lim.
\newblock {VideoGen-of-Thought}: Step-by-step generating multi-shot video with
  minimal manual intervention.
\newblock \emph{arXiv preprint arXiv:2412.02259}, 2024.

\bibitem[Zhou et~al.(2026)Zhou, Du, Xu, Wang, Zhuang, Zhang, Li, Hu, Su, and
  Chen]{zhou2026videomemory}
Jinsong Zhou, Yihua Du, Xinli Xu, Luozhou Wang, Zijie Zhuang, Yehang Zhang,
  Shuaibo Li, Xiaojun Hu, Bolan Su, and Ying-cong Chen.
\newblock {VideoMemory}: Toward consistent video generation via memory
  integration.
\newblock \emph{arXiv preprint arXiv:2601.03655}, 2026.

\bibitem[Zhou et~al.(2024)Zhou, Zhou, Cheng, Feng, and
  Hou]{zhou2024storydiffusion}
Yupeng Zhou, Daquan Zhou, Ming-Ming Cheng, Jiashi Feng, and Qibin Hou.
\newblock {StoryDiffusion}: Consistent self-attention for long-range image and
  video generation.
\newblock In \emph{Advances in Neural Information Processing Systems}, 2024.

\bibitem[Zhu et~al.(2026)Zhu, Zhao, He, Su, Li, and Zhu]{zhu2026causalforcing}
Hongzhou Zhu, Min Zhao, Guande He, Hang Su, Chongxuan Li, and Jun Zhu.
\newblock Causal forcing: Autoregressive diffusion distillation done right for
  high-quality real-time interactive video generation.
\newblock In \emph{International Conference on Machine Learning}, 2026.

\bibitem[Zhu et~al.(2025)Zhu, Zhang, Sun, Tian, and
  Tang]{zhu2025memorizegenerate}
Tianrui Zhu, Shiyi Zhang, Zhirui Sun, Jingqi Tian, and Yansong Tang.
\newblock Memorize-and-generate: Towards long-term consistency in real-time
  video generation.
\newblock \emph{arXiv preprint arXiv:2512.18741}, 2025.

\end{thebibliography}

}
\end{document}